\documentclass[10pt,twocolumn,letterpaper]{article}
\usepackage{algorithm}
\usepackage{algpseudocode}
\usepackage[T1]{fontenc}
\usepackage[pagenumbers]{cvpr}
\usepackage{amsmath,amssymb,mathtools,bm}
\usepackage{booktabs,multirow,array}
\usepackage{graphicx}
\usepackage{float} 
\usepackage{stfloats} 
\usepackage{xcolor}
\usepackage{xspace}
\usepackage{microtype}
\usepackage{enumitem}
\usepackage{tikz}
\usetikzlibrary{arrows.meta,positioning,fit,calc}

\definecolor{pixelblue}{RGB}{69,123,157}
\definecolor{voxelgreen}{RGB}{42,157,143}
\definecolor{liftorange}{RGB}{244,162,97}
\definecolor{gaussianred}{RGB}{231,111,81}
\tikzset{
  block/.style={draw,rounded corners,align=center,minimum height=7mm,
    inner xsep=4pt,font=\scriptsize,thick},
  arrow/.style={-{Latex[length=2mm]},thick},
  note/.style={font=\scriptsize,align=center}
}

\usepackage{colortbl}

\definecolor{cvprblue}{rgb}{0.21,0.49,0.74}
\usepackage[pagebackref,breaklinks,colorlinks,allcolors=cvprblue]{hyperref}

\def\confName{CVPR}
\def\confYear{2027}
\newcommand{\papertitle}{4K4World: Photorealistic Feed-Forward 3D Gaussian Splatting at 4K Resolution}
\title{\papertitle}
\author{%
Weiyi Xue$^{1}$ \quad Jialiang Chen$^{1}$ \quad Jiahao Lu$^{1}$ \quad Yuanhao Su$^{1}$ \quad Siqi Li$^{1}$ \\
Yulou Liu$^{1}$ \quad Yiheng Zhang$^{1}$ \quad Wenhao Hong$^{2}$ \quad Yi Wei$^{2}$ \quad Siwei Liu$^{2}$ \\
Sirui Han$^{1}$ \quad Haiping Wang$^{1,\ast}$ \quad Yuan Liu$^{1,\ast}$ \\
\vspace{0.3em}
$^{1}$The Hong Kong University of Science and Technology \\
$^{2}$2012 Laboratories, Huawei Technologies Co., Ltd. \\
{\small $^{\ast}$Corresponding authors}
}
\begin{document}

\makeatletter
\g@addto@macro\@maketitle{%
  \par
  \begingroup
    \centering
    \includegraphics[width=\textwidth]{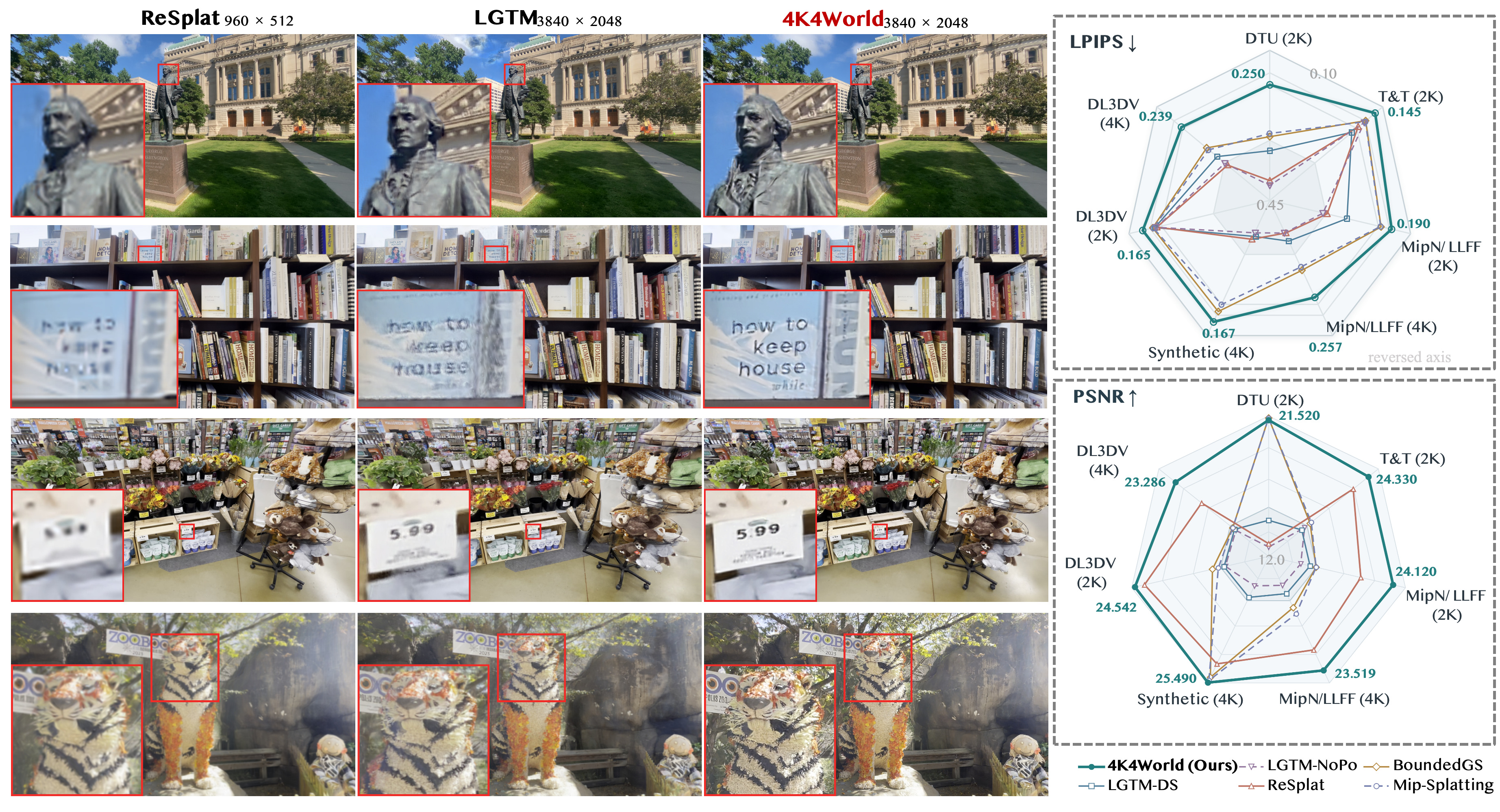}
    \par
    \def\@captype{figure}
    \vspace{-.2cm}
    \caption{4K4World enables feed-forward Gaussian prediction for 4K novel-view synthesis across diverse scenes. Compared with ReSplat and LGTM, our method preserves finer textures and sharper details in indoor and outdoor scenes. Trained only on DL3DV, it achieves strong novel-view quality across real and synthetic datasets at 2K and 4K, as summarized by the LPIPS and PSNR comparisons.}
    \label{fig:teaser}
  \endgroup
  \vspace{3em}%
}
\makeatother


\maketitle


\begin{abstract}
Feed-forward 3D Gaussian Splatting enables fast novel view synthesis, but scaling to a high resolution, like 4K or 2K, remains costly in memory and computation.
We present 4K4World, a framework that reconstructs a 3D Gaussian scene for 4K novel-view rendering from \textless 10 forward-facing 4K images in $\sim$2 seconds.
We first fuse multi-view observations in a sparse, non-uniform frustum voxel grid, reducing cross-view redundancy while allocating finer cells nearby and coarser cells farther away.
We then progressively incorporate 2K and 4K image features into the fixed grid to update the Gaussian prediction and recover fine detail.
Finally, a learned refiner uses differences between renderings and input images to update voxel features and correct the Gaussians.
Trained only on DL3DV, 4K4World outperforms feed-forward and per-scene optimization baselines in novel-view synthesis quality across six real and synthetic datasets covering indoor and outdoor scenes. \noindent\textbf{Project page:} \url{https://weiyixue999.github.io/4K4World.github.io/}
\end{abstract}

\section{Introduction}
\label{sec:intro}
Novel view synthesis (NVS) is important for 3D digital media, digital twins, and photorealistic rendering, where high-resolution results are increasingly needed.
3D Gaussian Splatting (3DGS)~\cite{kerbl2023gaussians} represents scenes with 3D Gaussians for real-time novel-view rendering.
Recent feed-forward methods~\cite{pixelsplat,depthsplat,resplat} predict these Gaussians directly from input images in seconds, avoiding minutes or hours of per-scene optimization and making NVS more practical.
However, scaling these methods to high-resolution NVS remains costly in memory and computation, with most operating at image widths of 960 pixels or less~\cite{volsplat,tokengs,resplat}.

Existing feed-forward methods allocate Gaussians in three main ways.
\textit{View-based} methods~\cite{pixelsplat,depthsplat,resplat} predict Gaussians per pixel in each input view, creating redundant and potentially inconsistent representations of the overlapping regions.
Moreover, Gaussian counts grow with image resolution and view count, making high-resolution NVS costly. For example, LGTM~\cite{lgtm} explores 4K rendering, but memory constraints limit its 4K training to at most two input views. 
\textit{Voxel-based} methods~\cite{volsplat} aggregate multi-view features into a shared 3D grid and predict Gaussians per occupied voxel, reducing redundancy and improving consistency. However, the grid size grows cubically with spatial resolution, making high-resolution reconstruction costly.
\textit{Token-based} methods~\cite{tokengs} predict Gaussians from learnable tokens without spatial anchors, allowing flexible placement in 3D. However, deciding where to place Gaussians and how many to use remains challenging; existing methods typically fix the token budget and operate at relatively low resolutions.

To this end, we propose \textit{4K4World}. From \textless 10 forward-facing images, it predicts a 3D Gaussian scene in $\sim 2$s, requiring only $\sim 20$G VRAM and enabling 4K NVS (Fig.~\ref{fig:teaser}).

\begin{figure}
    \centering
    \includegraphics[width=1\linewidth]{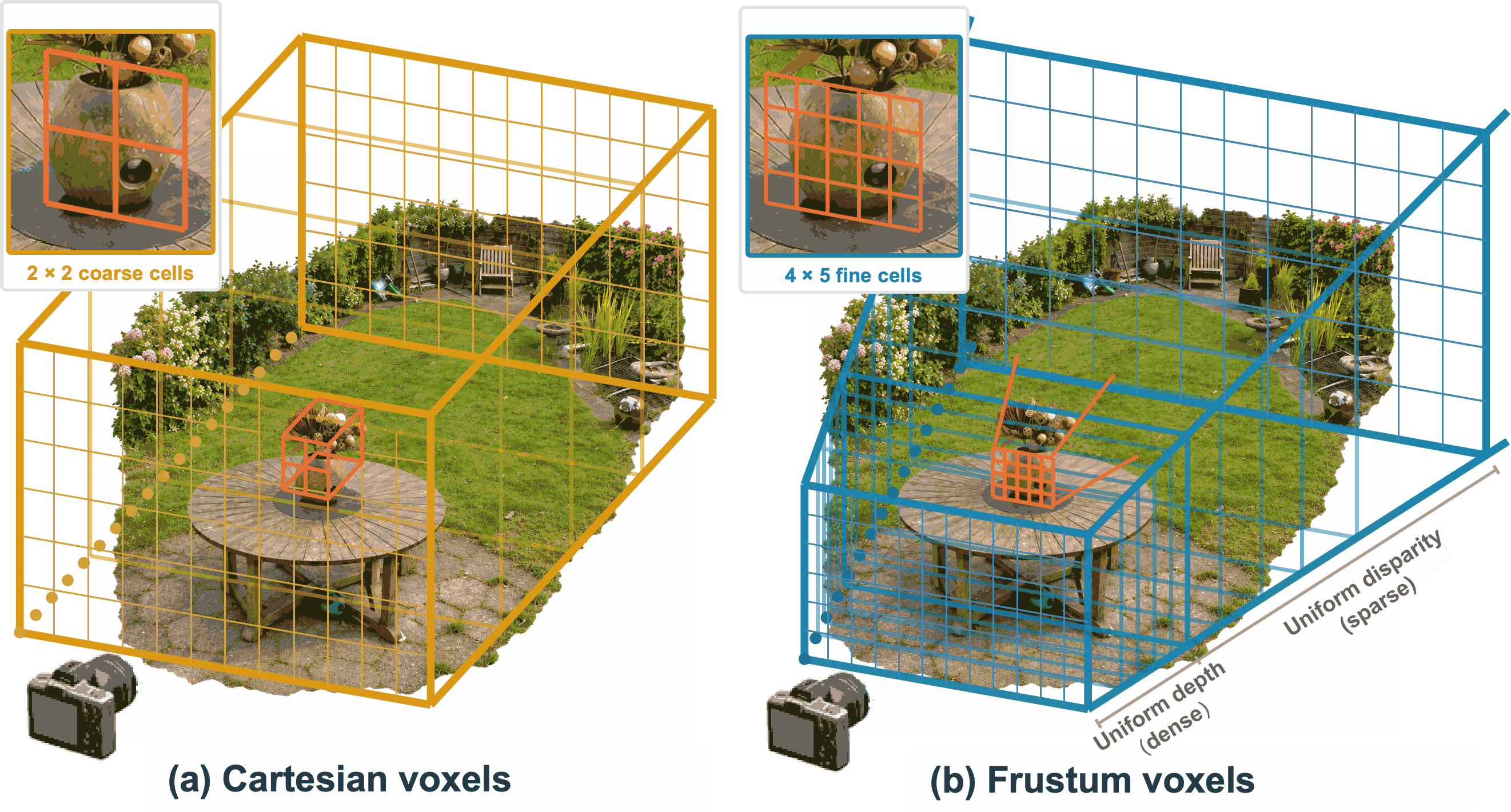}
    \vspace{-.5cm}
    \caption{Compared with a uniform Cartesian grid, our Frustum voxels feature a more logical non-uniform voxel distribution with finer voxels for the nearby vase.}
    \label{fig:voxel_comparison}
    \vspace{-.5cm}
\end{figure}

Our first contribution is \emph{Frustum Voxel Representation}, a module that adapts voxel-based Gaussian prediction to high-resolution NVS.
It retains the low redundancy of a shared 3D grid while controlling its computational cost through three designs, as shown in Fig.~\ref{fig:voxel_comparison}.
\textit{First}, for forward-facing inputs, we restrict the voxels to the central camera frustum, which largely covers the scope of input views.
\textit{Second}, input images typically resolve fine details nearby but provide less detail for distant regions~\cite{barron2022mipnerf360,wang2023f2nerf}. We thus design a non-uniform grid with finer cells nearby and coarser cells farther away.
\textit{Third}, we use offline feed-forward depth estimation to retain only occupied grid cells for Gaussian prediction, avoiding computation in empty space.
Together, these designs support efficient reconstruction and rendering at 1K resolution.

We next aim to extend the prediction to 4K rendering.
Recovering 4K detail in one step is difficult and costly, so we improve the Gaussian prediction in stages.
Our \emph{Hierarchical High-Resolution Lifting} progressively adds 2K and then 4K image features to the existing frustum grid.
At each stage, these features can update the decoded Gaussians by adding details missing from the previous prediction.
To correct remaining errors, \emph{Error-Guided Sparse Refinement} compares renderings of the current Gaussians with the input images. The residuals guide further updates to voxel features and Gaussian predictions.
Together, these operations gradually enable detailed 4K rendering on a fixed grid.

Trained on DL3DV~\cite{dl3dv}, 4K4World supports Gaussian prediction from 3–9 input images at resolutions up to 4K and generalizes to diverse real and synthetic scenes. On the 4K benchmarks, it reduces LPIPS by 15.6\% on average relative to the strongest competing baseline in each benchmark, spanning both feed-forward and per-scene optimization methods.

\section{Related Work}

\subsection{Feed-forward Gaussian Splatting}

\noindent\textbf{\textit{View-based Representations.}}
Early feed-forward 3DGS methods predominantly adopt pixel-aligned representations, predicting Gaussians from image features~\cite{pixelsplat,splatterimage,flash3d}. MVSplat~\cite{mvsplat} and DepthSplat~\cite{depthsplat} back-project predicted depth maps into point clouds and use the points as Gaussian centers. Subsequent works extend feed-forward reconstruction to unposed or unconstrained inputs~\cite{pf3plat,noposplat,yonosplat,hu2026infinisplat}, improve reconstruction fidelity through recurrent updates~\cite{resplat,gifsplat}, and reduce Gaussian redundancy through adaptive allocation~\cite{f4splat,adaptivesplat,ecosplat}. 
Despite these advances, methods relying on dense pixel-aligned Gaussian prediction still face representation redundancy and high computational costs for 3D feature interactions, particularly at high resolutions.

\noindent\textbf{\textit{Voxel/Anchor-based Representations.}}
Voxel-based methods organize multi-view information in a shared 3D space to reduce redundancy and facilitate structured feature aggregation. AnySplat ~\cite{anysplat} and SplatAnything~\cite{splatanything} employ differentiable voxelization to merge redundant pixel-wise Gaussians, while some methods~\cite{volsplat,lara,vssplat} predict Gaussian primitives from voxel-based representations.
However, conventional Cartesian voxel grids rely on uniform world-space sampling, overlooking perspective geometry and limiting spatial precision, making high-resolution reconstruction challenging.
AnchorSplat~\cite{anchorsplat} further introduces 3D anchors for compact reconstruction, but remains limited to relatively low rendering resolutions.
We share frustum-based organization with multiplane images (MPIs)~\cite{zhou2018stereo,han2022single}, which anchor scenes as separate image layers; we instead use a 3D voxel grid for feature learning and Gaussian prediction.

\noindent\textbf{\textit{Token-based Representations.}}
TokenGS~\cite{tokengs} introduces learnable Gaussian tokens to decouple primitive count from input resolution and view count. Subsequent variants~\cite{tokensplat,locusgs,c3g} further improve compact Gaussian prediction and multi-view feature aggregation. However, these methods primarily focus on efficient Gaussian allocation and lack explicit structured 3D neighborhoods for spatial feature interactions, while high-fidelity NVS with fine-grained textures at high resolutions remains underexplored.
\begin{figure*}[t]
  \centering
  \includegraphics[width=\textwidth]{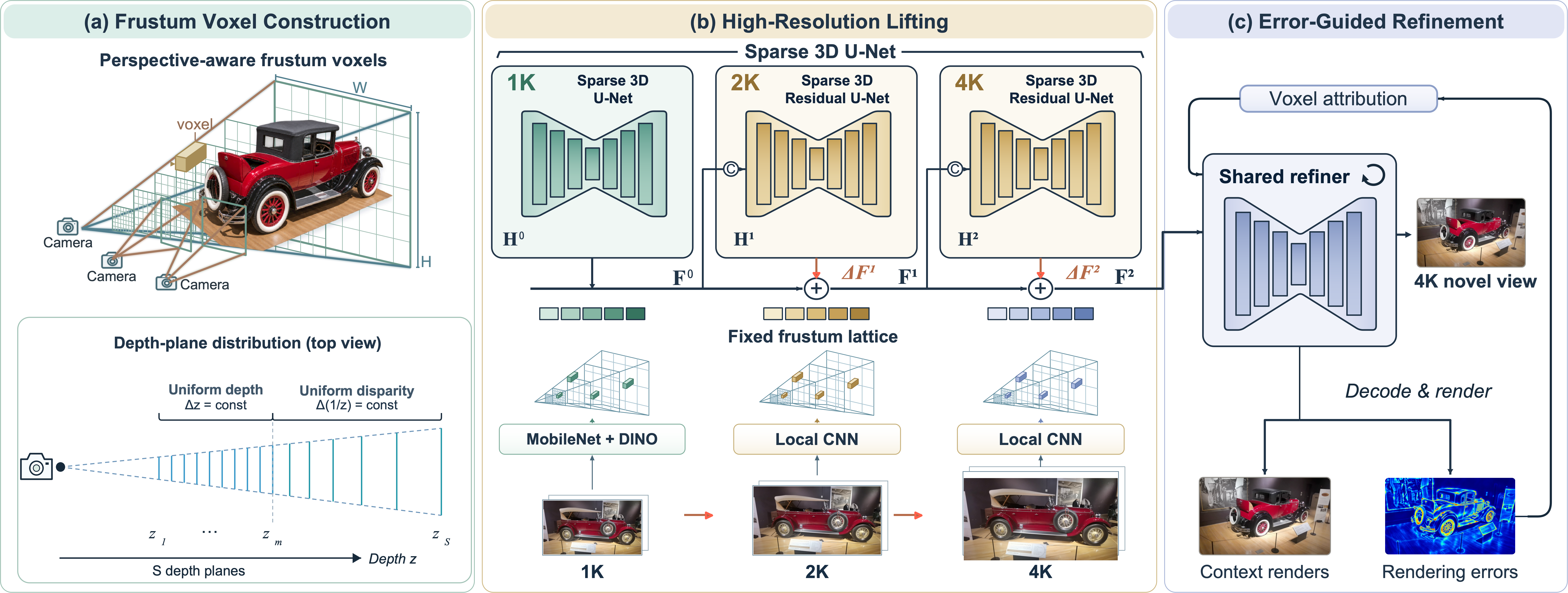}
  \caption{Our framework first constructs a perspective-aware frustum voxel grid for base reconstruction (Sec.~\ref{sec:frustum}). It then progressively incorporates higher-resolution image features through residual updates on the same grid (Sec.~\ref{sec:lift}). Finally, a feed-forward refiner uses multi-scale rendering errors to iteratively refine voxel features (Sec.~\ref{sec:error-refinement}).}
  \label{fig:method_overview}
  \vspace{-.4cm}
\end{figure*}

\subsection{High-Resolution 3D Reconstruction}
Optimization-based methods have explored high-resolution NVS through enhanced detail recovery~\cite{4knerf,uhdnerf} 
and efficient Gaussian representations~\cite{efficientgs} but still require scene-specific optimization. 
Recent feed-forward approaches explore high-resolution reconstruction without per-scene optimization. PanSplat~\cite{pansplat} enables 4K panoramic NVS, while SRSplat~\cite{srsplat} and SR3R~\cite{sr3r} focus on recovering high-resolution NVS from low-resolution inputs. 
LGTM~\cite{lgtm} achieves 4K feed-forward rendering through textured Gaussians.
However, its pixel-aligned representation limits scalability to more input views, with training restricted to two views. In contrast, our framework reconstructs standard 3D Gaussians using a compact Frustum Voxel Representation, reducing redundancy and supporting more input views. 

\section{Method}
\label{sec:method}

Given $V$ forward-facing input images $\{I_j\}_{j=0}^{V-1}$, we predict a 3D Gaussian scene for novel-view rendering up to 4K.
Our framework consists of three components.
\emph{Frustum Voxel Representation} fuses multi-view observations in a sparse frustum grid and predicts a base Gaussian context feature under 1K-resolution supervision.
\emph{Hierarchical High-Resolution Lifting} then uses 2K and 4K image features to update the voxel features and Gaussian predictions on the same grid (Sec.~\ref{sec:lift}).
\emph{Error-Guided Sparse Refinement} further corrects the Gaussians using differences between input-view renderings and the input images (Sec.~\ref{sec:error-refinement}).

\subsection{Preprocessing}
\label{sec:preprocessing}
Given the input camera poses and intrinsics $K_j$, we estimate depth maps 
using MultiviewUnimatch~\cite{depthsplat}. 
We select a central input camera as reference camera and back-project depth pixels into a shared 3D point cloud.
For each retained point $p$, we store its position $x_p$ under the reference camera frustum, source view $j_p$, and normalized source-image coordinate $y_p\in[0,1]^2$.
After voxelization (Sec.~\ref{sec:frustum}), $q_p$ denotes its assigned voxel, and $V_q=\{p\mid q_p=q\}$ contains the points assigned to voxel $q$.
The source-image correspondences $(j_p,y_p)$ and assignments $q_p$ remain fixed across stages.

\subsection{Frustum Voxel Representation}
\label{sec:frustum}

The \textit{Frustum Voxel Representation} aggregates multi-view observations into a shared and perspective-aligned sparse 3D grid within the reference camera frustum, with Gaussians decoded from occupied cells.

\noindent\textbf{\textit{Sparse Frustum grid construction.}}
As shown in Fig.~\ref{fig:method_overview}(a), we discretize the reference camera frustum into a $W\times H\times S$ voxel grid.
The lateral resolution $W\times H$ matches the 1K base input resolution, while $S$ depth planes determine the depth resolution.
We use a hybrid schedule of $S=402$ planes to preserve nearby geometry while covering distant regions efficiently.
The 384 near planes are uniformly spaced in depth ($z_{s+1}-z_s \equiv \Delta_z$), while the 18 far planes are uniformly spaced in inverse depth ($z_s^{-1}-z_{s+1}^{-1} \equiv \Delta_\rho$).
Together with image-aligned lateral sampling, this produces smaller cells nearby and larger cells farther away.
We index each voxel by $q=(u,v,s)$ and denote its 3D center by $x_q$. Further details of the voxel parameters and point-to-voxel assignment are given in the Supplementary Material.

Overall, the voxel indices form a regular 3D lattice, on which we activate only cells with $V_q\ne\varnothing$ for sparse 3D feature learning. We emphasize that although the feed-forward geometry estimator contains errors that bias the voxel distribution, it still provides a sufficiently reasonable distribution to support reliable Gaussian predictions. We will show such robustness in our experiments.

\noindent\textbf{\textit{Voxel feature extraction.}}
For initialization, using the image-to-point correspondences from Sec.~\ref{sec:preprocessing}, we first sample corresponding image features as the features of reconstructed points. Then, point features of the same voxel are pooled to form voxel features.

Specifically, for each point $p\in V_q$, we sample the multi-scale MobileNetV3~\cite{mobilenetv3} and DINOv2~\cite{dinov2} features from input image $I_{j_p}$ at $y_p$ and concatenate them into a base image descriptor $f_p^0$.
We collect its RGB, viewing direction, depth confidence~\cite{depthsplat}, and offset $x_p-x_q$ into an attribute vector $g_p$.
An observation encoder $\psi_P$ combines these appearance and geometric cues into a point feature:
\begin{equation}
h_p^0=\psi_P(f_p^0,g_p).
\label{eq:point_feature}
\end{equation}
These point features are then averaged within each voxel to obtain its initial voxel feature:
\begin{equation}
H_0(q)=\frac{1}{|V_q|}\sum_{p\in V_q}h_p^0.
\label{eq:voxel_pooling}
\end{equation}
Pooling merges observations from different input images into one shared voxel feature. Afterwards, a sparse 3D U-Net $\psi_U$ aggregates spatial context over the initialized occupied lattice, producing the base voxel features $F_0=\psi_U(H_0)$.

\noindent\textbf{\textit{Voxel Gaussian decoding.}}
A perspective-aware~\cite{sharp} Gaussian head $\psi_G$ processes each voxel feature $F_0(q)$ into one Gaussian, including its position offset relative to the voxel center, opacity, spherical harmonic coefficients, rotation, and scale. Details of Gaussian scale and covariance decoding are provided in the Supplementary Material.
We jointly train the observation encoder $\psi_P$, sparse 3D U-Net $\psi_U$, and Gaussian head $\psi_G$ using input images and rendering supervision at lower resolution, i.e. 1K, to learn the base scene geometry and appearance. These modules are then frozen for subsequent lifting and refinement.

\subsection{Hierarchical High-Resolution Lifting}
\label{sec:lift}

In this section, we progressively lift the reconstruction from 1K to 2K and then 4K. We denote these resolutions by $r_0$, $r_1$, and $r_2$, respectively.
With the base modules frozen, we inject higher-resolution image features into the same occupied grid to update the Gaussian prediction.

\noindent\textbf{\textit{High-resolution queries and residual updates.}}
At lifting stage $t\in\{1,2\}$, a shallow CNN encodes the input images at resolution $r_t$ into feature maps.
For each point $p$, we sample $f_p^t$ using the same source-image correspondence $(j_p,y_p)$.
With the frozen encoder $\psi_P$ and attributes $g_p$, we encode point features and pool them over $V_q$ for new voxel features:
\begin{equation}
\begin{aligned}
h_p^t&=\psi_P(f_p^t,g_p), \ 
H_t(q)&=\frac{1}{|V_q|}\sum_{p\in V_q}h_p^t.
\end{aligned}
\label{eq:highres_voxel_features}
\end{equation}

Then, a lightweight sparse 3D U-Net $\psi_U^t$ concatenates $H_t$ with the preceding voxel features $F_{t-1}$ and predicts a residual for voxel feature updating:
\begin{equation}
F_t=F_{t-1}+\psi_U^t(F_{t-1},H_t).
\label{eq:hierarchical_lifting}
\end{equation}
The shared Gaussian head decodes $F_t$ into updated Gaussians, with the occupied grid and Gaussian count fixed.

\noindent\textbf{\textit{Stage-wise training.}}
We train the 2K and 4K lifting modules in order, under rendered-image supervision at their respective resolutions.
At stage $t$, all preceding stages and the shared Gaussian head remain frozen, and only the current module is optimized using the rendering loss $\mathcal L_{r_t}$.
Gradients pass through the renderer and frozen head to the current module, but stop at $F_{t-1}$.
Earlier stages therefore require no backward computation or saved internal activations, reducing memory demands for high-resolution training.

\subsection{Error-Guided Sparse Refinement}
\label{sec:error-refinement}

In this section, we adopt residual-guided refinement of ReSplat~\cite{resplat} to our frustum representation, using a module shared across resolutions $r_t$.

\noindent\textbf{\textit{Error attribution.}}
At iteration $k$, we render the current Gaussians from the input cameras at resolution $r_t$ and compare the resulting images with the input images.
We denote the RGB and CNN feature residual at location $y$ in input image $I_j$ by $e_j^k(y)$.
Then, we send the pixel residual back to the contributing voxels using the same compositing weights as the forward rendering.
A voxel receives stronger feedback where its Gaussian contributes more to the pixel.

Specifically, for voxel $q$, we aggregate weighted residuals across pixels and input views into its error feature:
\begin{equation}
E_k(q)=\sum_{j,y}w_{jyq}^k\,e_j^k(y),
\label{eq:voxel_error_attribution}
\end{equation}
where $w_{jyq}^k$ is the rendering contribution of voxel $q$'s Gaussian to location $y$ in input view $j$.
In practice, a dedicated CUDA kernel directly accumulates these weighted residuals using the current alpha-compositing weights, without explicit pixel-to-Gaussian correspondences. Details are in the Supplementary Material.

\noindent\textbf{\textit{Recurrent correction.}}
We initialize $Z_0=F_t$ and use a sparse 3D U-Net $\psi_R$ to predict the residual correction:
\begin{equation}
Z_{k+1}=Z_k+\psi_R(Z_k,E_k).
\label{eq:iterative_refinement}
\end{equation}
The frozen head $\psi_G$ decodes $Z_{k+1}$ into updated Gaussians, which are rendered again to recompute the error features.
We use one or two recurrent updates, keeping the occupied cells and Gaussian count fixed.
During training, the base and lifting modules remain frozen. Error descriptors are treated as stop-gradient inputs, while gradients propagate through the recurrent feature updates. The refiner is trained across resolutions.
At inference, the refiner predicts scene corrections without per-scene parameter optimization.

\begin{figure*}
    \centering
    \includegraphics[width=1\linewidth]{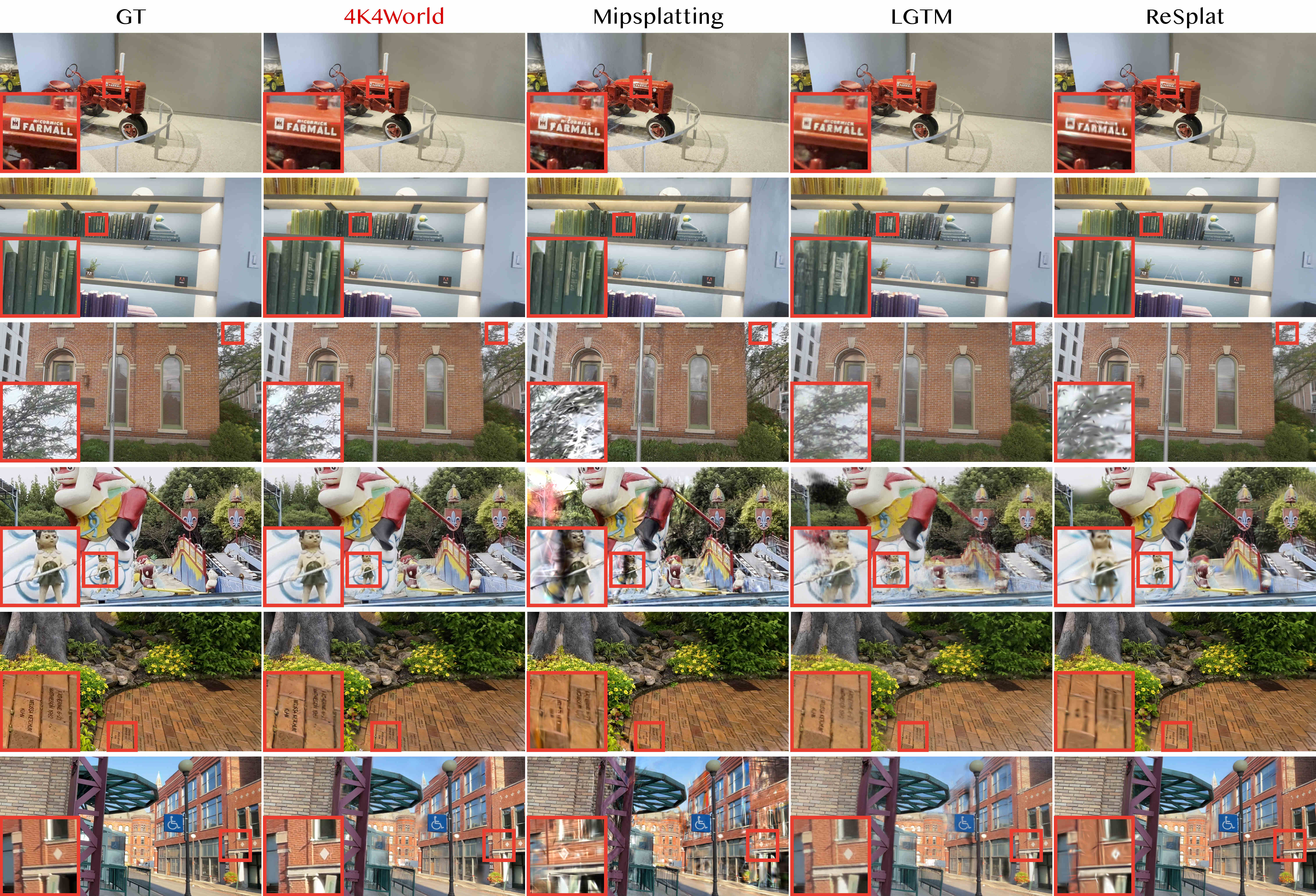}
    \vspace{-.5cm}
    \caption{\textit{Comparison on DL3DV benchmark.} Our method produces more stable results with fewer overfitting-induced artifacts than optimization-based methods and sharper renderings than LGTM. For ReSplat, we render its Gaussians directly at 4K instead of upsampling lower-resolution renderings; the resulting images exhibit high-frequency, needle-like artifacts rather than blur.}
    \vspace{-.4cm}
    \label{fig:placeholder}
\end{figure*}
\section{Experiments}
\label{sec:experiments}
\subsection{Implementation Details}
\noindent\textbf{\textit{Training Data}.}
We construct the training set exclusively from DL3DV~\cite{dl3dv}, filtering $\sim$8K scenes from over 10K scenes.
For each sample, we select five input views with optical-axis yaw angles spanning approximately $-35^\circ$ to $+35^\circ$ relative to a central reference view, covering a span of 30--300 frames.
For the 4K lifting stage, we use a subset of 3,500 scenes, as many video-derived 4K images provide limited additional detail over their 2K counterparts, potentially due to motion blur and illumination variations.

\noindent\textbf{\textit{Training Details.}}
We train on eight NVIDIA RTX 4090 GPUs (48 GB each).
The base predictor and the 2K/4K lifting modules are trained sequentially for 40K/20K/20K iterations at $960\times512$, $1920\times1024$, and $3840\times2048$ (width $\times$ height), respectively, using matching input and supervision resolutions.
All stages share a fixed FVR grid, $(W,H,S)=(960,512,402)$, comprising 384 near-range planes uniform in depth and 18 far-range planes uniform in inverse depth.
The base sparse 3D U-Net $\psi_U$ has 192 input channels and two downsampling stages; the lifting networks $\psi_U^t$ and refiner $\psi_R$ each use one downsampling stage.

After base training, only the current lifting module is updated, with preceding stages frozen.
The refiner is trained separately at different resolutions, with all preceding modules frozen.
Trainable parameter counts (M) for the base, 2K lifting, 4K lifting, and refinement modules are 242, 32, 32, and 33, respectively.
Further architectural details appear in the Supplementary Material.

\subsection{Experimental Protocol}
\noindent\textbf{\textit{Testsets.}}
We evaluate on six source datasets covering different scene types.
DL3DV~\cite{dl3dv} serves as the in-domain benchmark at 2K and 4K.
For cross-dataset evaluation, DTU~\cite{aanas2016dtu} provides controlled object-centric captures, while Tanks and Temples (TT)~\cite{knapitsch2017tanks} covers large-scale real-world scenes; both are evaluated at resolutions up to 2K.
We combine Mip-NeRF 360~\cite{barron2022mipnerf360}
and LLFF~\cite{mildenhall2019llff} into a single evaluation group, denoted ML, spanning real indoor and outdoor scenes and evaluated at 2K and 4K.
All evaluation scenes were excluded from training for both our method and the baselines.
We additionally construct a 4K synthetic dataset (Syn) by rendering THuman~\cite{yu2021function4d} characters in diverse Unreal Engine 5 scenes to evaluate high-resolution detail recovery.
Overall, evaluation covers approximately 220 scenes and 300 sequences.
For all datasets, we select forward-facing view subsets with optical-axis yaw angles spanning approximately $-35^\circ$ to $+35^\circ$ relative to the reference view; the five DL3DV input views span 107 sampled frames on average.
See the Supplementary Material for detailed protocols.

\noindent\textbf{\textit{Metrics}.}
We report PSNR, SSIM~\cite{ssim}, and LPIPS~\cite{lpips} at the resolutions specified above.
Since our reconstruction is confined to the base-view frustum, we apply identical frustum masks to all methods for each target view.
 
\noindent\textbf{\textit{Baselines}.}
Scaling most existing feed-forward Gaussian reconstruction methods to 4K remains challenging.
ReSplat~\cite{resplat} achieves SoTA feed-forward reconstruction quality through iterative Gaussian refinement without per-scene optimization, achieving resolution up to 1K.
For 4K comparison, we combine DepthSplat~\cite{depthsplat} and NoPoSplat~\cite{noposplat} with LGTM~\cite{lgtm}, denoted LGTM-DS and LGTM-NoPo.
In the qualitative comparisons in Figs.~\ref{fig:teaser}, \ref{fig:placeholder}, and~\ref{fig:nvs_comparison}, ``LGTM'' denotes LGTM-DS.
The backbones predict the spatial distribution of Gaussians, while LGTM adapts per-Gaussian textures for 2K/4K appearance details. 
Optimization-based methods, including BoundedGS~\cite{deng2026boundedgs} and Mip-Splatting~\cite{mipsplatting}, also support high-resolution training and rendering but require per-scene optimization.
Baseline implementation details are provided in the Supplementary Material.

\subsection{Main Results}
\begin{figure*}[t]
    \centering
    \includegraphics[width=1\linewidth]{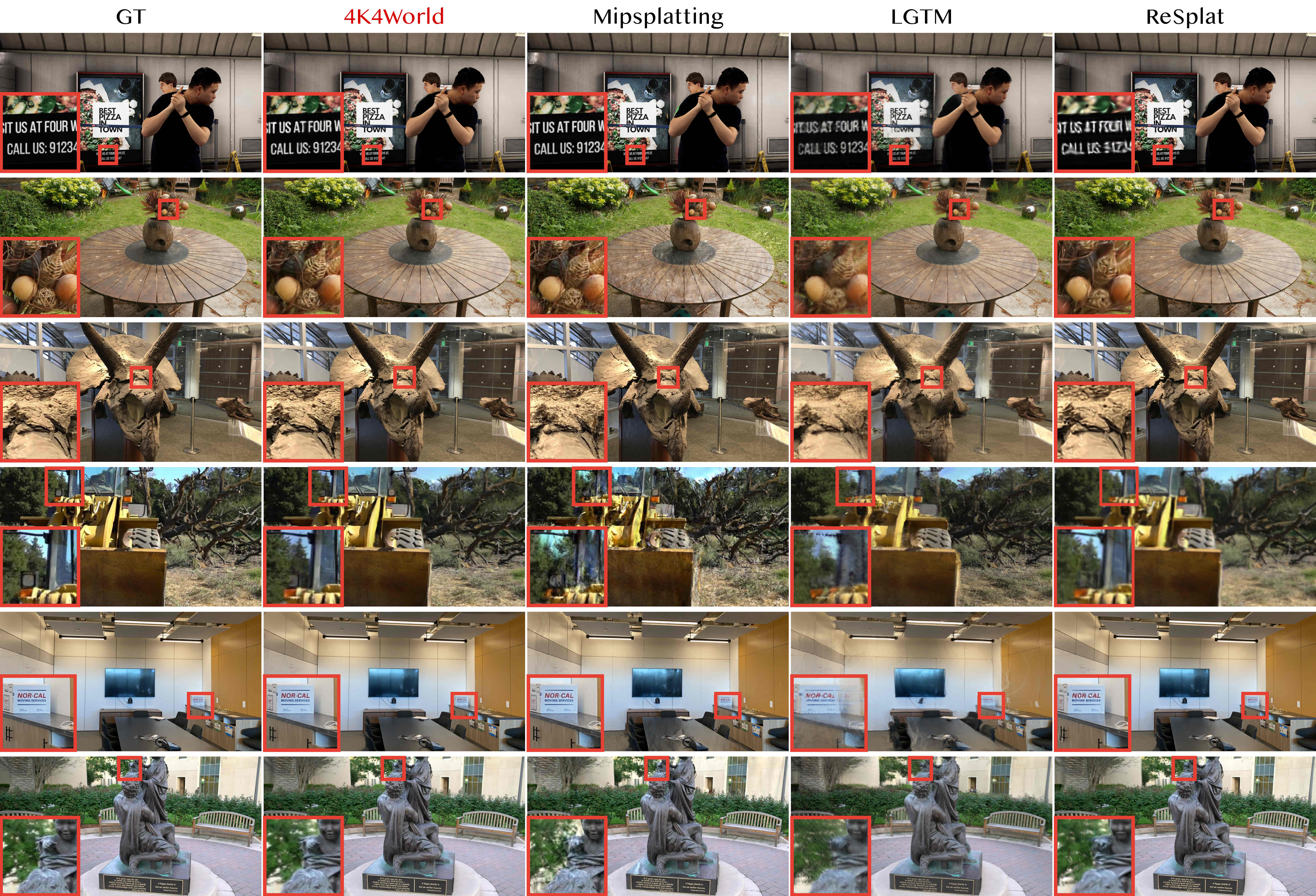}
    \vspace{-.5cm}
    \caption{\textit{Cross-dataset generalization.} Our method produces sharp renderings with the fewest visual artifacts across all evaluated datasets.}
    \label{fig:nvs_comparison}
    \vspace{-.2cm}
\end{figure*}

\begin{table}[t]
    \centering
    \caption{Comparison with feed-forward methods on DL3DV at 2K and 4K resolution. Input-view and novel-view metrics are reported separately. Best and second-best results are bold and underlined. ``*'' indicates ReSplat can only achieve 1K. ``Time'' includes preprocessing, prediction, and refinement.}
    \vspace{-0.2cm}
    \label{tab:dl3dv_results}
    \label{tab:dl3dv_2k}
    \label{tab:dl3dv_4k}
    \label{tab:source_view}
    \small
    \setlength{\tabcolsep}{1.5pt}
    \renewcommand{\arraystretch}{1.12}
    \resizebox{\columnwidth}{!}{%
    \begin{tabular}{lccccccc}
        \toprule
        \multirow{2}{*}{Method}
        & \multicolumn{3}{c}{Input views}
        & \multicolumn{3}{c}{Novel views}
        & \multirow{2}{*}{Time (s)$\downarrow$} \\
        \cmidrule(lr){2-4} \cmidrule(lr){5-7}
        & LPIPS$\downarrow$ & SSIM$\uparrow$ & PSNR$\uparrow$
        & LPIPS$\downarrow$ & SSIM$\uparrow$ & PSNR$\uparrow$ & \\
        \hline\hline
        \multicolumn{8}{l}{\textit{2K Resolution}} \\
        ReSplat* & 0.210 & \underline{0.887} & \underline{28.584} & 0.230 & \underline{0.841} & \underline{24.370} & \textbf{0.69} \\
        LGTM-DS & 0.206 & 0.852 & 23.318 & \underline{0.221} & 0.815 & 22.236 & \underline{0.80} \\
        LGTM-NoPo & \underline{0.185} & 0.878 & 25.225 & 0.227 & 0.794 & 21.911 & 1.01 \\
        \textbf{Ours} & \textbf{0.111} & \textbf{0.931} & \textbf{28.601} & \textbf{0.165} & \textbf{0.863} & \textbf{24.542} & 1.72 \\
        \midrule
        \multicolumn{8}{l}{\textit{4K Resolution}} \\
        ReSplat* & 0.310 & 0.820 & 23.353 & 0.310 & \underline{0.819} & \underline{23.120} & \textbf{0.69} \\
        LGTM-DS & 0.282 & 0.842 & 22.827 & \underline{0.291} & 0.815 & 21.737 & \underline{0.87} \\
        LGTM-NoPo & \underline{0.270} & \underline{0.863} & \underline{24.501} & 0.301 & 0.798 & 21.354 & 1.12 \\
        \textbf{Ours} & \textbf{0.170} & \textbf{0.916} & \textbf{27.965} & \textbf{0.239} & \textbf{0.838} & \textbf{23.286} & 2.16 \\
        \bottomrule
    \end{tabular}%
    }
    \vspace{-.3cm}
\end{table}

\begin{table}[t]
    \centering
    \caption{Novel-view synthesis on DL3DV compared with per-scene optimization methods at 2K and 4K. Best and second-best results are bold and underlined. ``Time'' covers the full workflow.}
    \vspace{-0.2cm}
    \label{tab:dl3dv_opt_results}
    \small
    \setlength{\tabcolsep}{3pt}
    \renewcommand{\arraystretch}{1.12}
    \resizebox{0.75\columnwidth}{!}{%
    \begin{tabular}{lcccc}
        \toprule
        Method & LPIPS$\downarrow$ & SSIM$\uparrow$ & PSNR$\uparrow$ & Time (s)$\downarrow$ \\
        \hline\hline
        \multicolumn{5}{l}{\textit{2K Resolution}} \\
        BoundedGS & \underline{0.212} & 0.835 & \underline{23.148} & \underline{98.52} \\
        Mip-Splatting & 0.214 & \underline{0.837} & 23.043 & 227.02 \\
        \textbf{Ours} & \textbf{0.165} & \textbf{0.863} & \textbf{24.542} & \textbf{1.72} \\
        \midrule
        \multicolumn{5}{l}{\textit{4K Resolution}} \\
        BoundedGS & \underline{0.279} & 0.821 & \underline{22.277} & \underline{226.57} \\
        Mip-Splatting & 0.280 & \underline{0.831} & 22.255 & 796.89 \\
        \textbf{Ours} & \textbf{0.239} & \textbf{0.838} & \textbf{23.286} & \textbf{2.16} \\
        \bottomrule
    \end{tabular}%
    }
    \vspace{-0.4cm}
\end{table}

\noindent\textbf{\textit{In-Domain Evaluation on DL3DV.}}
We evaluate on 140 DL3DV test scenes, each containing one to three video clips. Tables~\ref{tab:dl3dv_results} and~\ref{tab:dl3dv_opt_results} compare our method with feed-forward and per-scene optimization methods, respectively.

\noindent \emph{(1) Comparison with feed-forward methods.} Our method achieves the best input-view and novel-view metrics at both 2K and 4K (Tab.~\ref{tab:dl3dv_results}).
At 4K, we reduce LPIPS by 37.0\% on input views and 17.9\% on novel views relative to the second-best result in each case.
These indicate that the recovered detail generalizes across viewpoints.

ReSplat remains competitive in PSNR at 2K through iterative refinement, but its 1K prediction limits fine detail recovery at 4K.
Our method progressively incorporates 2K and 4K image features into the Gaussian prediction, allowing it to recover details available in higher-resolution inputs.
Figure~\ref{fig:placeholder} illustrates these differences: our method produces sharper textures than LGTM and fewer high-frequency, needle-like artifacts than ReSplat in 4K renderings.

\noindent \emph{(2) Comparison with per-scene optimization.} Feed-forward prediction avoids iterative parameter updates for each new scene, keeping reconstruction fast at high resolution. Specifically, our 4K reconstruction takes 2.16\,s, approximately $105\times$ faster than the fastest optimization baseline (Tab.~\ref{tab:dl3dv_opt_results}).

Moreover, with sparse inputs, limited geometric constraints allow the optimization baselines to overfit the input views, producing artifacts when rendered from novel viewpoints (Fig.~\ref{fig:placeholder}).
Our method also achieves higher novel-view quality at both resolutions, with 14.3\% lower LPIPS than the second-best result at 4K.

\begin{table*}[t]
    \centering
    \caption{Cross-dataset comparison. TT denotes Tanks and Temples; ML combines Mip-NeRF 360 and LLFF; Syn denotes the synthetic dataset. Best and second-best results are shown in bold and underlined, respectively.}
    \vspace{-.3cm}
    \label{tab:cross_dataset_results}
    \label{tab:nvs_results}
    \small
    \setlength{\tabcolsep}{3pt}
    \renewcommand{\arraystretch}{1.12}
    \resizebox{\textwidth}{!}{%
    \begin{tabular}{lccccccccccccccc}
        \toprule
        \multirow{2}{*}{Method}
        & \multicolumn{3}{c}{DTU-2K}
        & \multicolumn{3}{c}{TT-2K}
        & \multicolumn{3}{c}{ML-2K}
        & \multicolumn{3}{c}{ML-4K}
        & \multicolumn{3}{c}{Syn-4K} \\
        \cmidrule(lr){2-4} \cmidrule(lr){5-7}
        \cmidrule(lr){8-10} \cmidrule(lr){11-13}
        \cmidrule(lr){14-16}
        & LPIPS $\downarrow$ & SSIM $\uparrow$ & PSNR $\uparrow$
        & LPIPS $\downarrow$ & SSIM $\uparrow$ & PSNR $\uparrow$
        & LPIPS $\downarrow$ & SSIM $\uparrow$ & PSNR $\uparrow$
        & LPIPS $\downarrow$ & SSIM $\uparrow$ & PSNR $\uparrow$
        & LPIPS $\downarrow$ & SSIM $\uparrow$ & PSNR $\uparrow$ \\
        \hline\hline
        \multicolumn{16}{l}{\textit{Feed-Forward}} \\
        ReSplat* & 0.406 & 0.715 & 14.082 & 0.242 & \underline{0.830} & \underline{24.299} & 0.299 & 0.759 & \underline{23.910} & 0.363 & 0.762 & \underline{23.501} & 0.345 & 0.846 & 24.920 \\
        LGTM-DS & 0.328 & \underline{0.798} & 17.886 & 0.256 & 0.805 & 21.496 & 0.280 & 0.721 & 21.521 & 0.339 & 0.742 & 21.241 & 0.354 & 0.824 & 22.164 \\
        LGTM-NoPo & 0.417 & 0.703 & 13.533 & 0.209 & 0.800 & 22.291 & 0.309 & 0.625 & 19.389 & 0.363 & 0.681 & 19.180 & 0.364 & 0.770 & 19.303 \\
        \midrule
        \multicolumn{16}{l}{\textit{Per-scene Optimization}} \\
        BoundedGS & 0.296 & 0.777 & \textbf{21.785} & \underline{0.201} & 0.813 & 23.175 & \underline{0.2380} & 0.758 & 22.900 & \underline{0.2841} & 0.7661 & 23.130 & \underline{0.217} & \textbf{0.904} & 25.330 \\
        Mip-Splatting & \underline{0.295} & 0.778 & \underline{21.750} & 0.203 & 0.822 & 23.244 & 0.2384 & \underline{0.761} & 22.914 & 0.2874 & \underline{0.7813} & 23.021 & 0.249 & \underline{0.901} & \underline{25.424} \\
        \midrule
        \textbf{Ours} & \textbf{0.250} & \textbf{0.809} & 21.520 & \textbf{0.145} & \textbf{0.859} & \textbf{24.330} & \textbf{0.190} & \textbf{0.800} & \textbf{24.120} & \textbf{0.257} & \textbf{0.784} & \textbf{23.519} & \textbf{0.167} & 0.891 & \textbf{25.490} \\
        \bottomrule
    \end{tabular}%
    }
    \vspace{-.3cm}
\end{table*}

\noindent\textbf{\textit{Cross-Dataset Generalization.}}
We evaluate real-scene transfer on DTU, Tanks and Temples, and ML that combines 9 scenes from Mip-NeRF 360 and 6 scenes from LLFF. 
Tab.~\ref{tab:cross_dataset_results} jointly reports these real-scene results and Syn-4K, with our method achieving the lowest LPIPS in all five settings and the highest PSNR in four.

\noindent \emph{(1) Real-scene transfer.} Relative to the best competing LPIPS in each setting, our method reduces LPIPS by 15.3\% on DTU-2K, 27.9\% on TT-2K, 20.2\% on ML-2K, and 9.5\% on ML-4K.
These gains extend across object-centric captures and larger real-world scenes and persist at both ML rendering resolutions.
These results demonstrate robust generalization across diverse scene types and rendering resolutions.

\noindent \emph{(2) Real-to-synthetic transfer.} Motion blur can obscure high-resolution details in video-derived DL3DV images or other realworld testsets. Syn-4K thus further evaluates clear detail recovery in synthetic scenes.
Despite training exclusively on real DL3DV data, our method achieves 25.490 dB PSNR and 0.167 LPIPS on Syn-4K NVS, reducing LPIPS by 23.0\% relative to BoundedGS and 51.6\% relative to ReSplat.
These results demonstrate transfer to synthetic scenes beyond the training distribution.
Qualitative comparisons in Fig.~\ref{fig:nvs_comparison} further illustrate sharper 4K textures and fewer artifacts.

\subsection{Ablation Studies}
We analyze the effectiveness of our designs and assess robustness and limitations of our method. Additional analyses like reconstruction beyond the reference frustum are discussed in the Supplementary Material.

\begin{figure}[tbp]
  \centering
  \includegraphics[width=\linewidth]{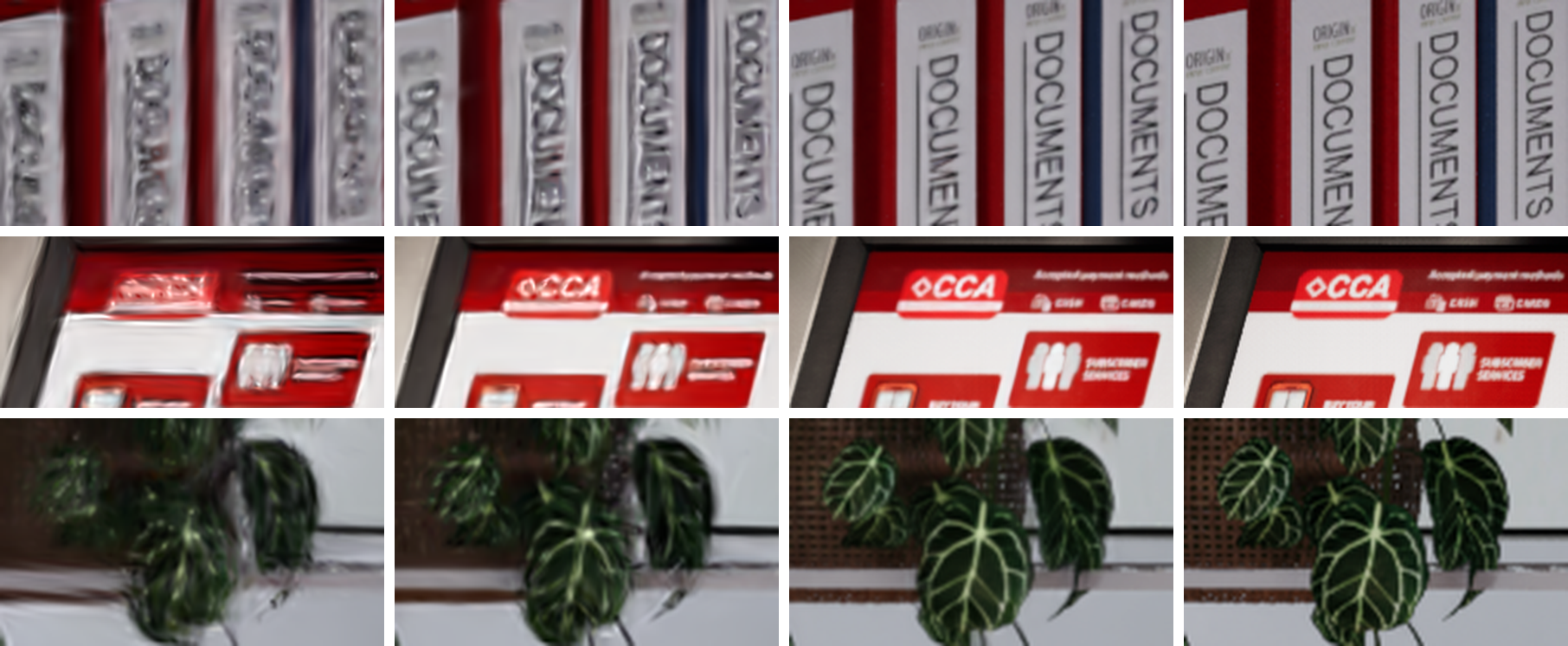}
  \par\vspace{1pt}
  {\footnotesize
    \noindent\makebox[0.25\linewidth][c]{Base}%
    \makebox[0.25\linewidth][c]{2K}%
    \makebox[0.25\linewidth][c]{4K}%
    \makebox[0.25\linewidth][c]{GT}\par}
    \vspace{-.2cm}  
  \caption{4K renderings from different stages.}
  \label{fig:hhrl_ablation}
  \vspace{-.3cm}
\end{figure}

\noindent\textbf{\textit{Hierarchical High-Resolution Lifting (HHRL)}.}
We render Gaussians from the base, 2K, and 4K stages. This ablation is conducted on our synthetic dataset, which provides high-quality 4K ground-truth images.
As shown in Tab.~\ref{tab:hhrl_ablation} and Fig.~\ref{fig:hhrl_ablation}, HHRL substantially reduces LPIPS, indicating improved perceptual sharpness.  For 4K rendering, each stage yields substantial improvements, particularly in LPIPS. For 2K rendering, the 2K stage performs best. This is expected, as evaluation is conducted at 2K, where introducing 4K features provides no further benefit.

\begin{table}[t]
    \centering
    \caption{Ablating Error-Guided Sparse Refinement at 4K.}
    \label{tab:egsr_ablation}
    \vspace{-.3cm}
    \small
    \setlength{\tabcolsep}{3pt}
    \renewcommand{\arraystretch}{1.12}
    \resizebox{\columnwidth}{!}{
    \begin{tabular}{@{}lccccccc@{}}
        \toprule
        \multirow{2}{*}{Method}
        & \multicolumn{3}{c}{Novel view}
        & \multicolumn{3}{c}{Input view}
        & \multirow{2}{*}{Time (s) $\downarrow$} \\
        \cmidrule(lr){2-4} \cmidrule(lr){5-7}
        & LPIPS $\downarrow$
        & SSIM $\uparrow$
        & PSNR $\uparrow$
        & LPIPS $\downarrow$
        & SSIM $\uparrow$
        & PSNR $\uparrow$
        & \\
        \hline\hline
        Iter = 0          &0.246 & 0.832 & 22.890 & 0.195 & 0.891 & 25.670 & 1.21 \\
        Iter = 1          & \underline{0.240} & \textbf{0.838} & \underline{23.250} & \underline{0.175} & \underline{0.911} & \underline{27.256} & 1.70 \\
        Iter = 2          & \textbf{0.239} & \textbf{0.838} & \textbf{23.286} & \textbf{0.170}& \textbf{0.916}  & \textbf{27.965} & 2.16 \\
        \bottomrule
    \end{tabular}
    }
    \vspace{-.3cm}
\end{table}

\begin{table}[t]
    \centering
    \caption{Ablating Hierarchical High-Resolution Lifting.}
    \vspace{-.3cm}
    \label{tab:hhrl_ablation}
    \small
    \setlength{\tabcolsep}{3pt}
    \renewcommand{\arraystretch}{1.12}
    \resizebox{\columnwidth}{!}{
    \begin{tabular}{lcccccc}
        \toprule
        \multirow{2}{*}{Method}
        & \multicolumn{3}{c}{Rendering at 2K}
        & \multicolumn{3}{c}{Rendering at 4K} \\
        \cmidrule(lr){2-4} \cmidrule(lr){5-7}
        & LPIPS $\downarrow$
        & SSIM $\uparrow$
        & PSNR $\uparrow$
        & LPIPS $\downarrow$
        & SSIM $\uparrow$
        & PSNR $\uparrow$ \\
        \hline\hline
        Base Stage & 0.183& 0.882 & 24.938  &0.286 &0.855 &24.190 \\
        2K Stage   & \underline{0.139} & \textbf{0.897} & \textbf{25.378} & \underline{0.230} &\underline{0.880} &\underline{24.975}\\
        4K Stage   & \textbf{0.138} & \underline{0.896} & \underline{25.372} &\textbf{0.167} &\textbf{0.891} &\textbf{25.490}\\
        \bottomrule
    \end{tabular}
    }
    \vspace{-.5cm}
\end{table}

\noindent\textbf{\textit{Error-Guided Sparse Refinement}.}
We evaluate 0, 1, and 2 refinement iterations on DL3DV-4K (Tab.~\ref{tab:egsr_ablation}).
Refinement improves both input and novel view quality, increasing PSNR by 2.30/0.40 dB, after two updates.
The gains on novel views indicate that input-view residuals provide useful feedback for correcting the shared 3D representation.

\noindent\textbf{\textit{Generalization Across View Counts}.}
Although trained with five 4K input images, our voxel-based model accommodates varying numbers of input views.
We evaluate three and nine input views on 140 DL3DV scenes, keeping the viewing range identical to the five-view setting, with 2K results reported in Tab.~\ref{tab:view_comparison}.
Our method achieves the lowest LPIPS and highest SSIM under both view counts.
With three views, LPIPS is 0.203, 16.8\% lower than the best competing result.
With nine views, our method leads all three metrics.
Increasing the input-view count from three to nine raises PSNR from 22.150 to 24.421 dB (+2.27 dB) and reduces LPIPS from 0.203 to 0.164 (19.2\%).
These results demonstrate generalization beyond the training view count and effective use of additional observations.

\begin{table}[t]
    \centering
    \caption{Results with different numbers of input views at 2K.}
    \vspace{-.2cm}
    \label{tab:view_comparison}
    \small
    \setlength{\tabcolsep}{3pt}
    \renewcommand{\arraystretch}{1.12}
    \resizebox{\columnwidth}{!}{%
    \begin{tabular}{lcccccc}
        \toprule
        \multirow{2}{*}{Method}
        & \multicolumn{3}{c}{Input Views: 3}
        & \multicolumn{3}{c}{Input Views: 9} \\
        \cmidrule(lr){2-4} \cmidrule(lr){5-7}
        & LPIPS $\downarrow$
        & SSIM $\uparrow$
        & PSNR $\uparrow$
        & LPIPS $\downarrow$
        & SSIM $\uparrow$
        & PSNR $\uparrow$ \\
        \hline\hline
        \multicolumn{7}{l}{\textit{Feed-Forward}} \\
        ReSplat*   & 0.263 & \underline{0.798} & \textbf{22.452} & 0.213 & 0.851 & \underline{24.315} \\
        LGTM-DS    & \underline{0.244} & 0.778 & 20.350 & 0.232 & 0.806 & 20.290 \\
        \midrule
        \multicolumn{7}{l}{\textit{Per-scene Optimization}} \\
        BoundedGS          & 0.274 & 0.761 & 19.986 & \underline{0.192} & 0.856 & 24.154 \\
        Mip-Splatting      & 0.279 & 0.759 & 19.852 & 0.193 & \underline{0.861} & 24.023 \\
        \midrule
        \textbf{Ours} & \textbf{0.203} & \textbf{0.813} & \underline{22.150} & \textbf{0.164} & \textbf{0.865} & \textbf{24.421} \\
        \bottomrule
    \end{tabular}%
    }
    \vspace{-.3cm}
\end{table}

\begin{figure}
    \centering
    \includegraphics[width=0.95\linewidth]{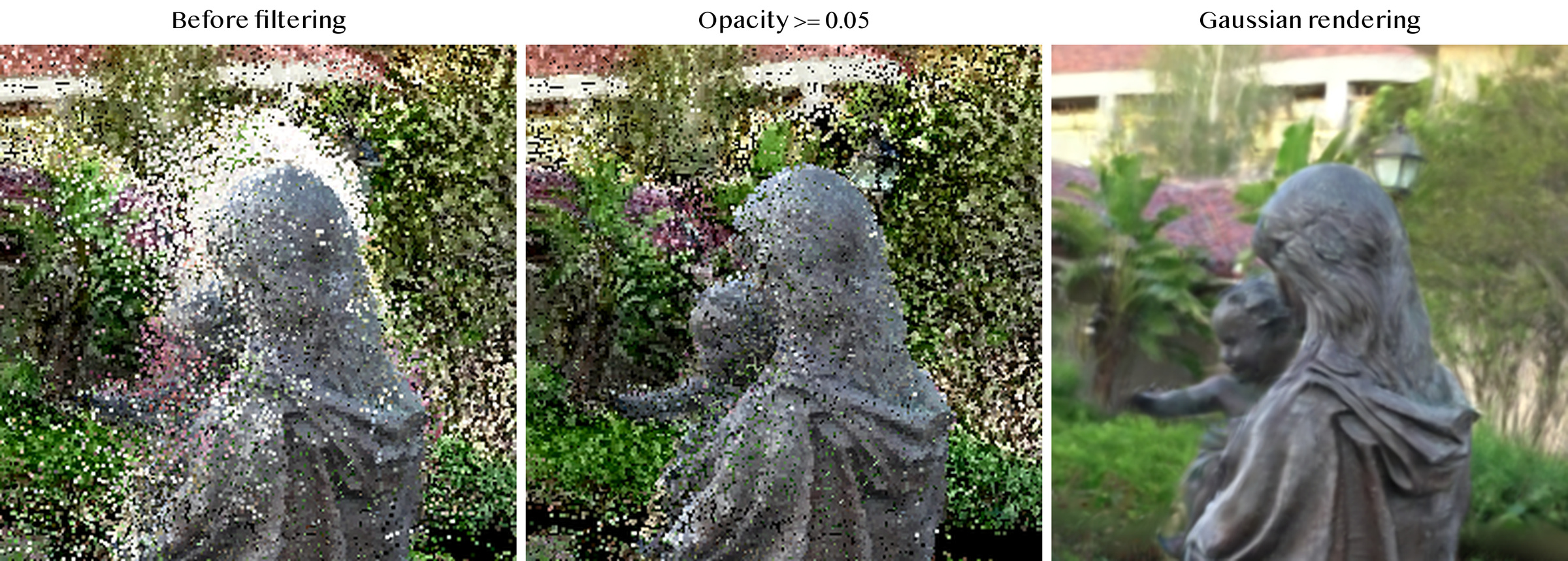}
    \vspace{-.2cm}
    \caption{Initialization point clouds; predicted Gaussian centers filtered by opacities ($\ge 0.05$); Gaussian renderings.}
    \vspace{-.5cm}
    \label{fig:point_refine}
\end{figure}

\noindent\textbf{\textit{Robustness to multiview reconstruction}.} 
Figure~\ref{fig:point_refine} shows noisy points in the initial reconstruction.
4K4World learns to adjust Gaussian positions and opacities during subsequent prediction and refinement, suppressing noise and producing a more accurate spatial distribution.
Replacing the default reconstruction with Pi3X~\cite{pi3} only yields a slight performance drop for different noise patterns in distant regions.
Further analysis is provided in the Supplementary Material.


\noindent\textbf{\textit{Limitation}.}
Our framework focuses on forward-facing reconstruction within a reference camera frustum. Lateral padding can easily extend it to nearby regions outside the reference camera without retraining, as shown in the Supplementary Material.
However, supporting larger viewpoint changes, such as looking behind, may require a panoramic frustum extension, which we plan to explore in future work.

\section{Conclusion}
We present 4K4World, a feed-forward 3DGS framework for photorealistic 4K NVS. Our Frustum Voxel Representation combines perspective-aware sampling with structured 3D feature learning, reducing Gaussian redundancy while preserving spatial precision. Hierarchical High-Resolution Lifting progressively recovers fine-grained details without increasing the underlying voxel grid resolution, effectively decoupling geometry learning from high-resolution detail recovery. Combined with efficient gradient-free iterative Gaussian refinement, we further improve fidelity. Extensive experiments across six datasets demonstrate superior reconstruction quality and strong generalization.

\clearpage

\appendix
\raggedbottom

\clearpage
\onecolumn
\begin{center}
  {\Large\bfseries \papertitle\par}
\end{center}
\section*{Supplementary Material}
\begingroup
\setcounter{tocdepth}{2}
\section*{Contents}
\makeatletter
\@starttoc{atoc}
\makeatother
\endgroup
\clearpage

\makeatletter
\let\supplement@addcontentsline\addcontentsline
\def\supplement@toc{toc}
\renewcommand{\addcontentsline}[3]{%
  \def\supplement@extension{#1}%
  \ifx\supplement@extension\supplement@toc
    \supplement@addcontentsline{atoc}{#2}{#3}%
  \else
    \supplement@addcontentsline{#1}{#2}{#3}%
  \fi
}
\makeatother

\twocolumn[{
\setlength{\columnwidth}{\textwidth}
\begin{figure}[H]
\section{Additional Comparisons with More Baselines}
\centering
\includegraphics[width=\textwidth]{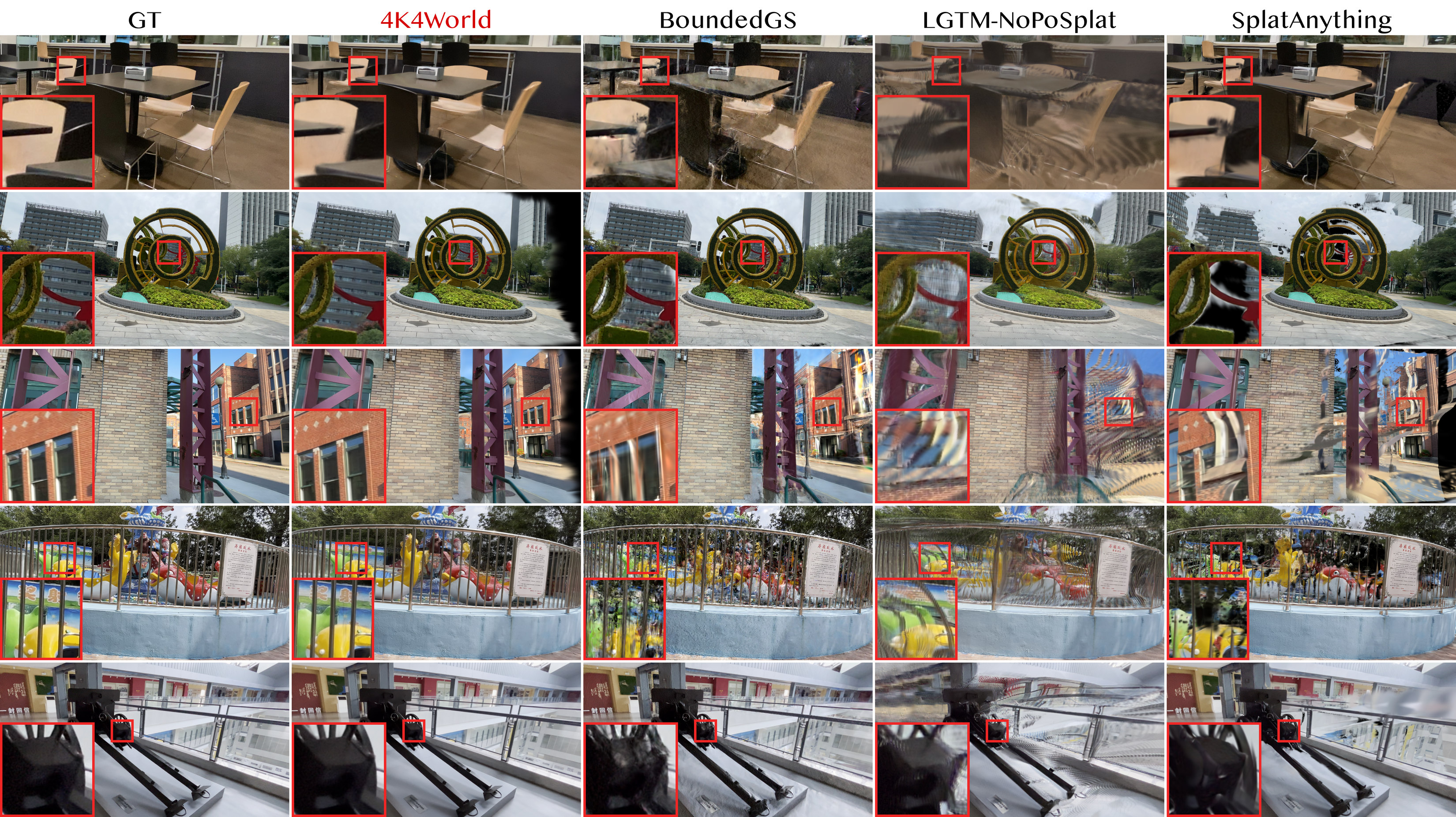}
\caption{Qualitative comparison with BoundedGS, LGTM-NoPoSplat, and SplatAnything.}
\label{fig:abla_comparison_other}
\end{figure}
\vspace{1em}
}]
\begin{figure}[H]
    \centering
    \begingroup
    \setlength{\unitlength}{\linewidth}
    \begin{picture}(1,1.026431718)
      \put(0,0){\includegraphics[width=\linewidth]{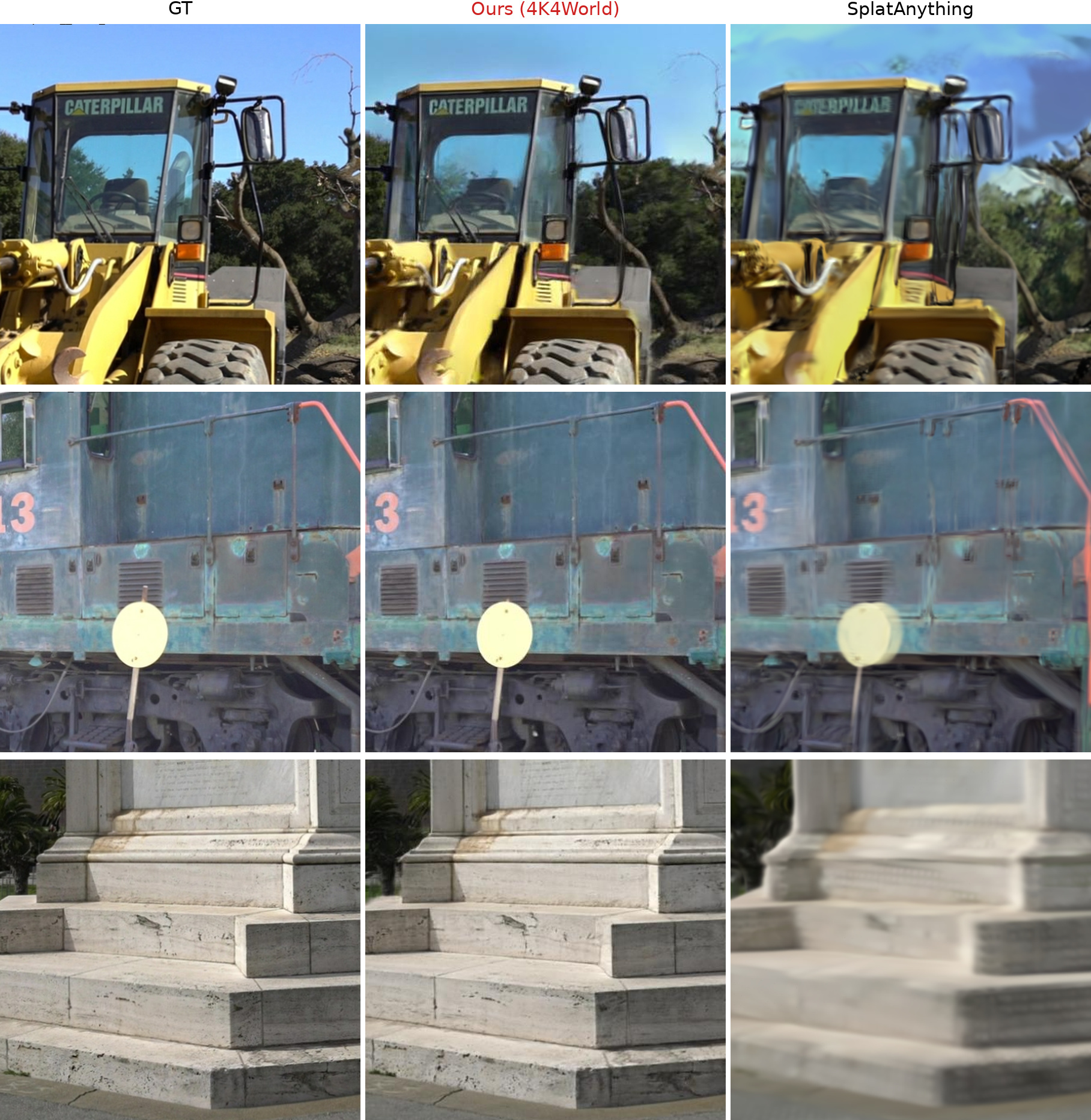}}
      \put(0,1.004405286){\includegraphics[width=\linewidth]{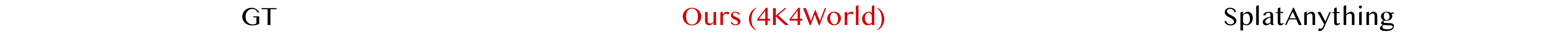}}
    \end{picture}
    \endgroup
    \caption{SplatAnything artifacts on Tanks and Temples.}
    \label{fig:splatanything_local_artifacts}
\end{figure}
\newpage
\noindent\textbf{\textit{Qualitative Comparisons with Other Baselines.}}
We present qualitative comparisons with additional baselines not visualized in the main text. As shown in Fig.~\ref{fig:abla_comparison_other}, BoundedGS exhibits limited generalization to novel viewpoints and produces visible artifacts, while LGTM-NoPoSplat produces numerous floaters and geometric distortions. As shown in Table~\ref{tab:cross_dataset_results} in the main text, our method achieves an LPIPS of 0.145 on Tanks and Temples at 2K, reducing LPIPS by 27.9\% relative to BoundedGS (0.201) and by 30.6\% relative to LGTM-NoPoSplat (0.209). We also evaluate SplatAnything~\cite{splatanything}, a feed-forward 3DGS method built on WorldMirror 2.0~\cite{hyworld2026} that introduces Gaussian Spacing Normalization. Under our 2K evaluation protocol on Tanks and Temples~\cite{knapitsch2017tanks}, our method achieves a PSNR of 24.33\,dB, compared with 19.10\,dB for SplatAnything, across 47 miniscenes and 168 target frames. As illustrated in Figs.~\ref{fig:abla_comparison_other} and~\ref{fig:splatanything_local_artifacts}, we observe ghosting and local distortions in some SplatAnything renderings. These artifacts may contribute to the performance gap, although other regions remain visually plausible.


\clearpage
\twocolumn[{
\setlength{\columnwidth}{\textwidth}
\section{Additional Ablation Studies}
\begin{figure}[H]
    \centering
    \includegraphics[width=\linewidth]{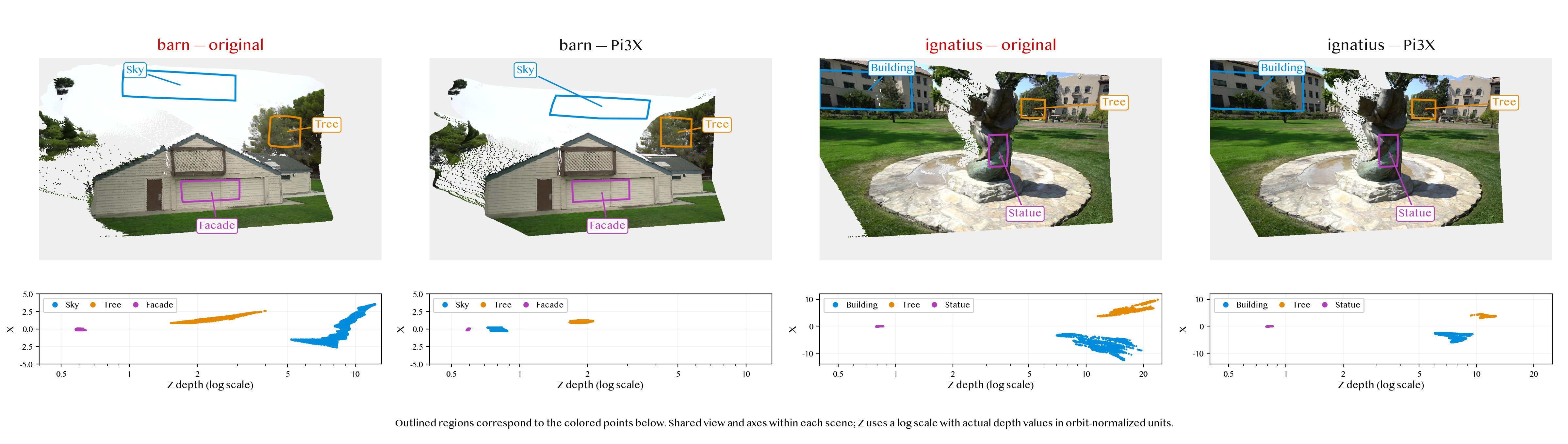}
    \caption{MultiviewUnimatch and Pi3X produce point clouds with distinct spatial distributions and error patterns. In particular, Pi3X places background regions, such as the sky, closer to the foreground and yields more compact background point distributions.}
    \label{fig:initialization_depth_distribution}
\end{figure}
\begin{figure}[H]
    \centering
    \includegraphics[width=\linewidth]{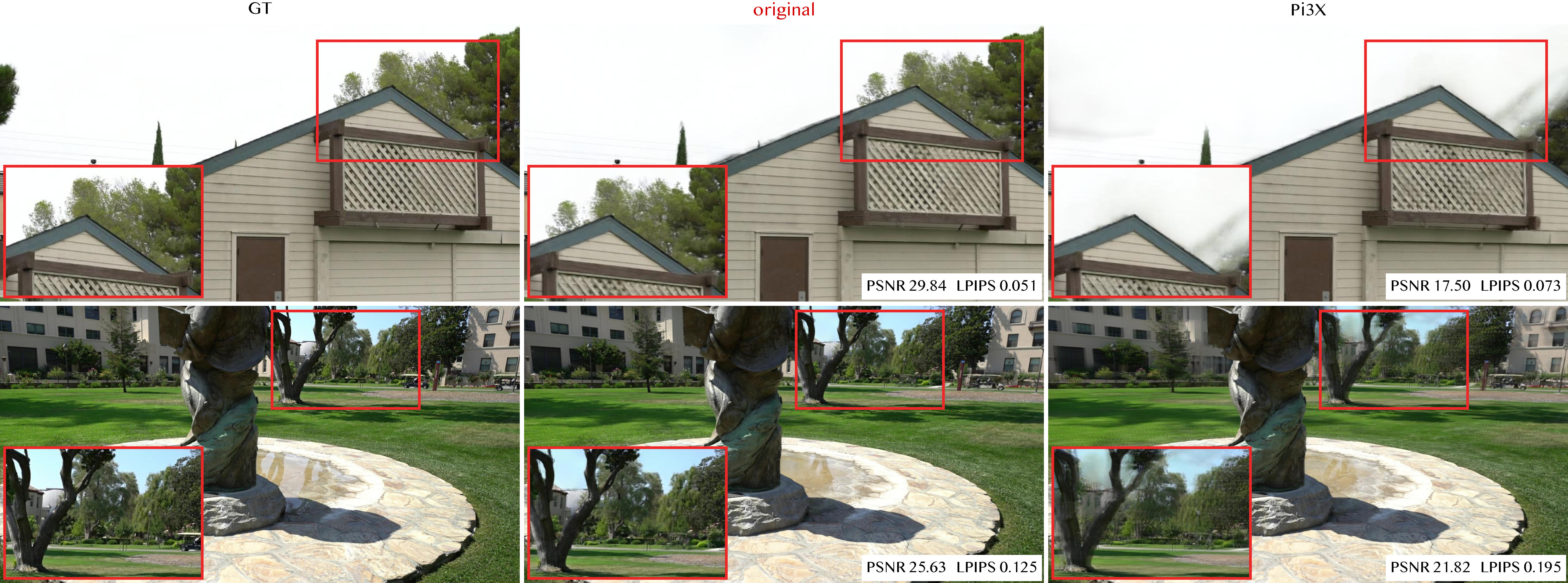}
    \caption{Background artifacts with Pi3X initialization caused by a mismatch between its background error distribution and that of MultiviewUnimatch.}
    \label{fig:pi3x_background_artifacts}
\end{figure}
\begin{figure}[H]
    \centering
    \includegraphics[width=\linewidth]{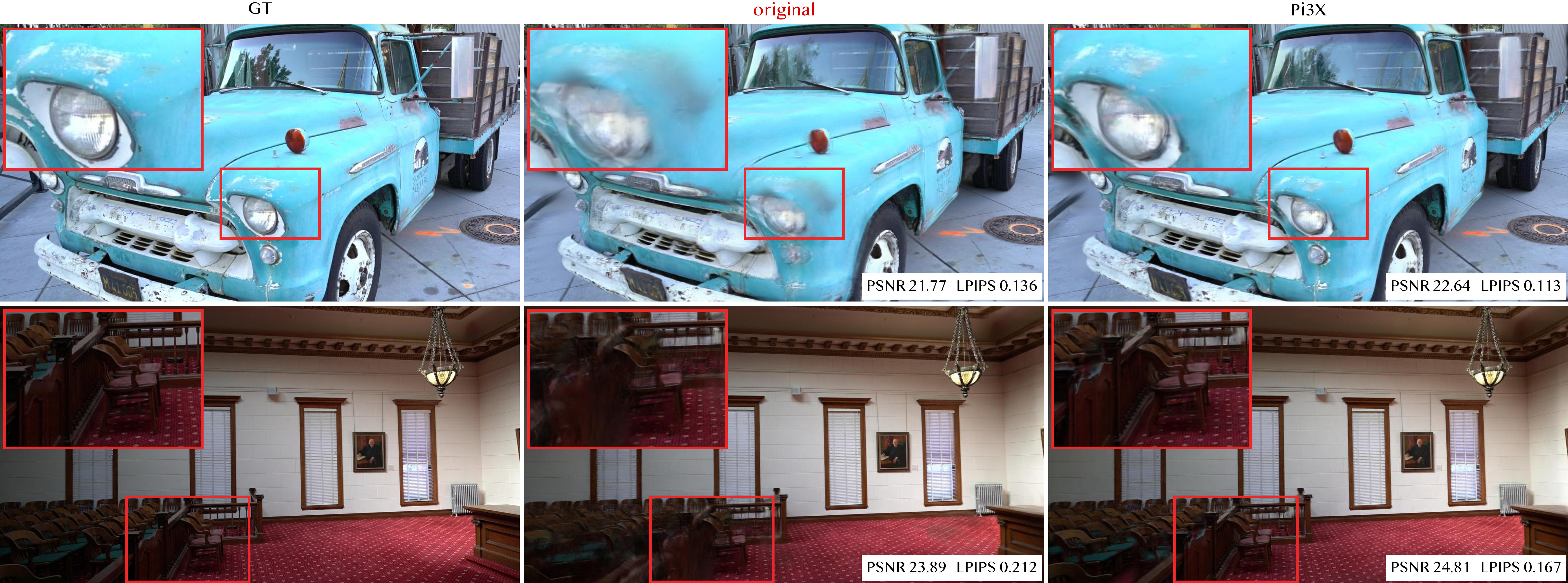}
    \caption{Pi3X initialization yields better results in some scenes, demonstrating the robustness of our method to different depth backbones.}
    \label{fig:pi3x_success_cases}
\end{figure}
}]

\subsection{Robustness to Depth Initialization}
Since our method uses 2D features from DINOv2 and MobileNetV3 without relying on 3D prior features from the depth backbone, it can robustly accommodate different depth initializations while partially correcting errors in the initial point clouds. We compare MultiviewUnimatch~\cite{depthsplat} and Pi3X~\cite{pi3} initialization for our method on Tanks and Temples at 2K resolution. As shown in Table~\ref{tab:depth_initialization_tnt}, replacing MultiviewUnimatch with Pi3X reduces target-view PSNR by 1.0449 dB and SSIM by 0.0228, and increases LPIPS by 0.0183.
Our qualitative analysis suggests that this degradation is related to a shift in the initialization error distribution. As illustrated in Fig.~\ref{fig:initialization_depth_distribution}, MultiviewUnimatch and Pi3X produce substantially different depth distributions in background regions, particularly the sky. Trained with MultiviewUnimatch initialization, our model learns to refine its characteristic errors, but has not been trained to handle the distinct error patterns introduced by Pi3X. This mismatch can leave inaccurate background geometry unresolved and lead to rendering artifacts, as shown in Fig.~\ref{fig:pi3x_background_artifacts}. The highlighted regions show missing background foliage and ghosting around trees, accompanied by lower PSNR and higher LPIPS in both examples. In contrast, Pi3X initialization can also yield high-quality renderings, as shown in Fig.~\ref{fig:pi3x_success_cases}. In these two examples, Pi3X achieves higher PSNR and lower LPIPS than MultiviewUnimatch initialization and better preserves the highlighted foreground details. These results suggest that the aggregate performance drop does not reflect a consistent disadvantage across all scenes and regions.
\begingroup
\setlength{\intextsep}{6pt}
\captionsetup{skip=3pt}
\begin{table}[H]
    \centering
    \small
    \setlength{\tabcolsep}{4pt}
    \caption{Initialization comparison on Tanks and Temples at 2K resolution.}
    \label{tab:depth_initialization_tnt}
    \resizebox{\columnwidth}{!}{%
    \begin{tabular}{lccc}
        \toprule
        Initialization & PSNR $\uparrow$ & SSIM $\uparrow$ & LPIPS $\downarrow$ \\
        \midrule
        MultiviewUnimatch & \textbf{24.3323} & \textbf{0.8586} & \textbf{0.1453} \\
        Pi3X & 23.2874 & 0.8358 & 0.1636 \\
        \bottomrule
    \end{tabular}%
    }
\end{table}
\endgroup

\subsection{Refinement of noisy initialization}
\begin{figure}[!t]
\captionsetup{skip=3pt}
    \centering
    \includegraphics[width=\linewidth]{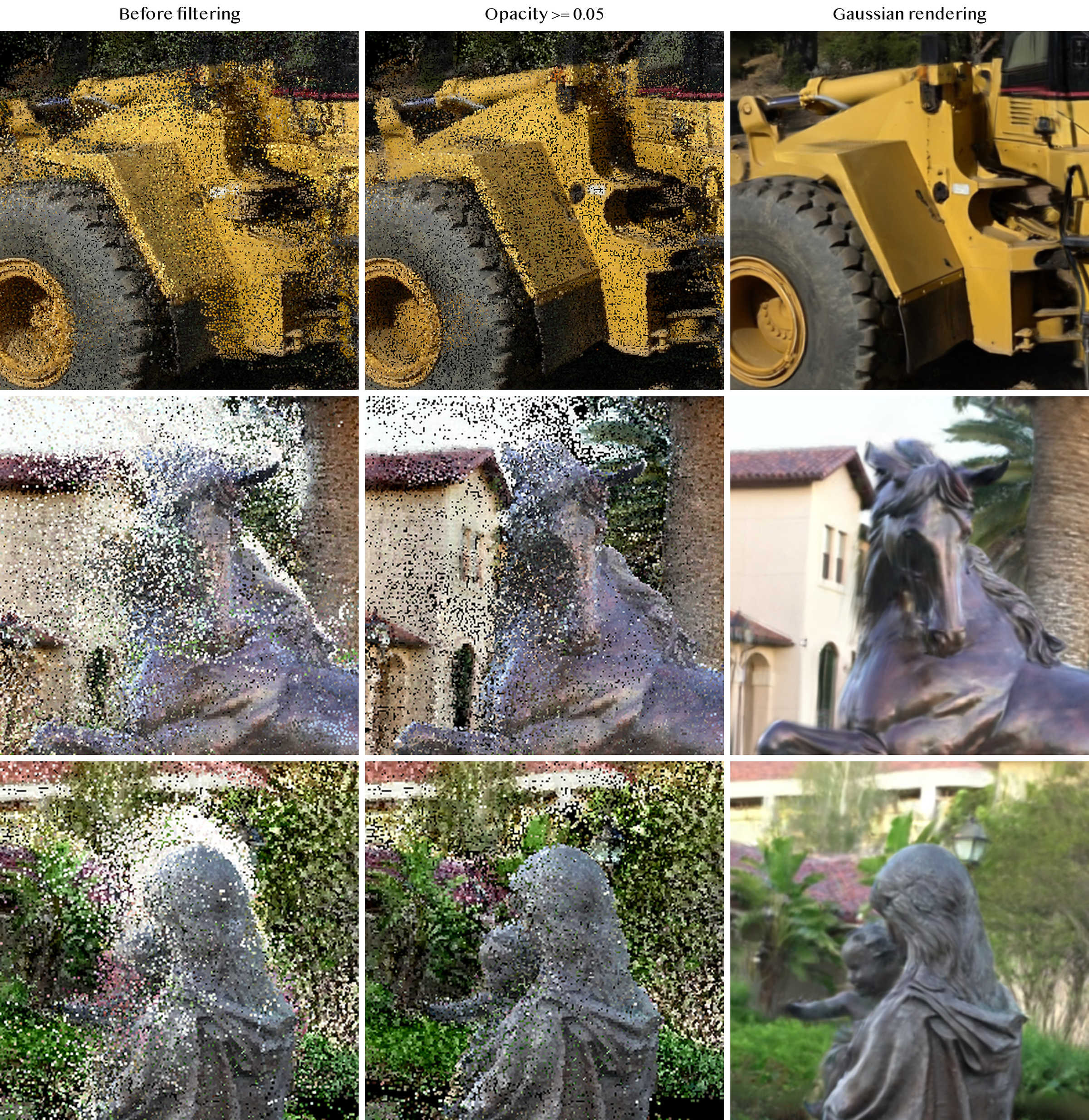}
    \caption{Initialization point clouds, refined Gaussian centers filtered at an opacity threshold of $0.05$, and Gaussian renderings.}
    \label{fig:gaussian_geometry_refinement}
\end{figure}

Our model predicts Gaussian position offsets, scales, and opacities. We visualize the initialization point cloud and the updated Gaussian centers after applying the predicted offsets and filtering at an opacity threshold of $0.05$. As shown in Fig.~\ref{fig:gaussian_geometry_refinement}, this removes many noisy points and spurious surface layers. The comparison suggests that the network learns to assign low opacity to erroneous geometry, suppressing its contribution to rendering. This learned filtering mechanism provides a degree of robustness to different depth backbones by suppressing errors in their initial geometry.

\subsection{More experiments on Frustum Voxels}
VolSplat~\cite{volsplat} represents scenes using a uniform Cartesian voxel grid. Choosing a suitable voxel size for high-resolution reconstruction is sensitive to scene scale: coarse voxels merge fine details, while smaller voxels reduce spatial aggregation. For a fixed scene extent, reducing the voxel size increases the number of cells in the full grid cubically, potentially compromising the compactness of the representation. 
As the active-voxel count approaches the number of initialization points, voxelization offers little compression and the representation approaches one occupied cell per point.

We evaluate VolSplat using different input resolutions and voxel sizes, including its default configuration with a long-side resolution of 256 pixels (1/15 of our long-side resolution of 3840 pixels) and a voxel size of 0.1. Percentages report the ratio of active voxels to initialization points. Table~\ref{tab:voxel_grid_statistics} summarizes the voxel statistics.
Fig.~\ref{fig:volsplat} compares reconstruction results across input resolutions and voxel sizes.

\begingroup
\setlength{\intextsep}{6pt}
\begin{table}[H]
\captionsetup{skip=3pt}
\centering
\scriptsize
\setlength{\tabcolsep}{2.5pt}
\renewcommand{\arraystretch}{0.9}
\caption{Voxel statistics. Ratio denotes active voxels / points.}
\label{tab:voxel_grid_statistics}
\begin{tabular}{@{}lcccc@{}}
\toprule
Method & Input & Voxel size & Grid (XYZ) & Ratio \\
\midrule
\multirow{5}{*}{VolSplat}
& \multirow{3}{*}{$256{\times}144$}
& 0.1   & $1137{\times}506{\times}971$      & 69.380\% \\
& & 0.05  & $2271{\times}1010{\times}1940$   & 84.399\% \\
& & 0.01  & $11353{\times}5046{\times}9698$  & 99.868\% \\
& \multirow{2}{*}{$960{\times}512$}
& 0.01  & $16648{\times}5995{\times}11369$  & 95.776\% \\
& & 0.001 & $166467{\times}59940{\times}113689$ & 99.998\% \\
\midrule
Ours & $3840{\times}2048$ & -- & $960{\times}512{\times}402$ & 66.134\% \\
\bottomrule
\end{tabular}
\par
\end{table}
\endgroup

At a voxel size of 0.1, VolSplat produces substantial holes in foreground regions, indicating insufficient spatial resolution. Halving the voxel size increases the number of cells in the full grid eightfold, yet holes persist even as the number of active voxels approaches the number of initialization points. With five $256\times144$ input views and a voxel size of $0.01$, VolSplat spans a grid of $11353\times5046\times9698$, and this ratio reaches $99.868\%$. Our method instead uses a $960\times512\times402$ frustum grid for five $3840\times2048$ input views, with an active-voxel ratio of $66.134\%$. Our frustum representation preserves spatial aggregation at 4K resolution without selecting a scene-dependent Cartesian voxel size, making it well suited to high-resolution, forward-facing reconstruction.

\begingroup
\setlength{\intextsep}{6pt}

\begin{figure}[H]
\captionsetup{skip=3pt}
    \centering
    \includegraphics[width=\linewidth]{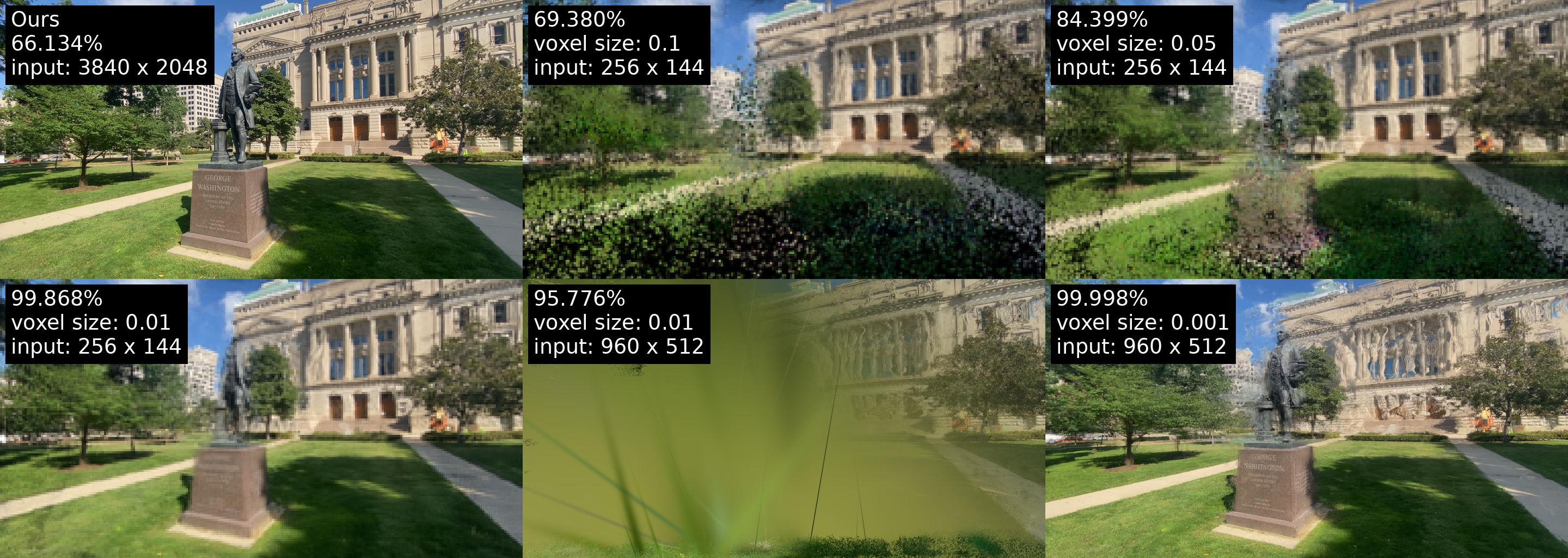}
    \caption{Frustum and Cartesian voxel representations at different input resolutions and voxel sizes. Percentages denote active voxels divided by initialization points.}
    \label{fig:volsplat}
\end{figure}
\endgroup

\subsection{Iterative Error Refinement}
\label{app:iterative_refinement}
\begin{figure}[htbp]
    \centering
    \IfFileExists{fig/iterative_refinement.jpg}{%
        \includegraphics[width=\linewidth]{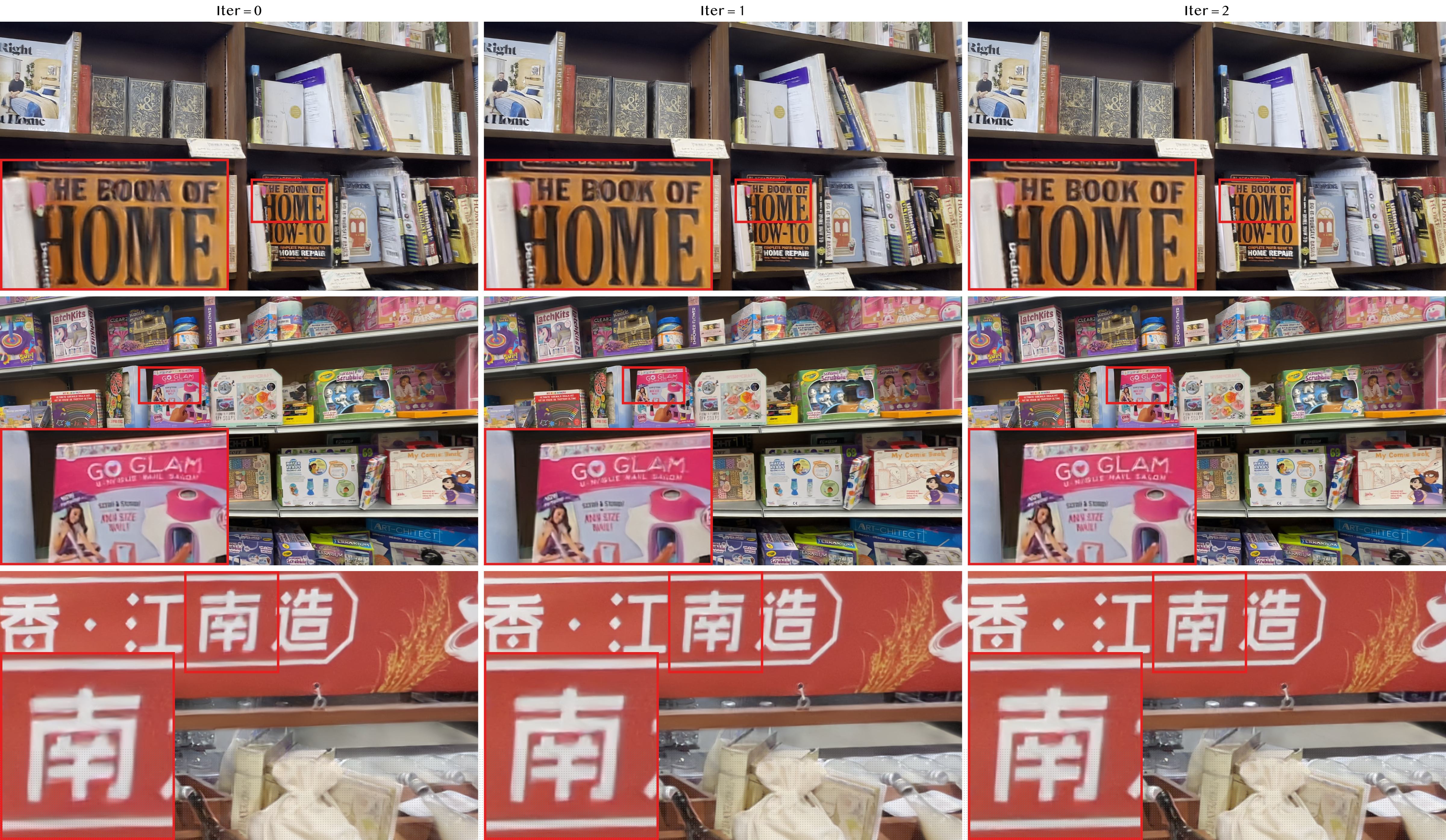}%
    }{%
        \fbox{\parbox[c][0.35\linewidth][c]{0.94\linewidth}{\centering Iterative refinement visualization\\Image pending}}%
    }
    \caption{Rendering results at different refinement iterations.}
    \label{fig:iterative_refinement}
\end{figure}

ReSplat~\cite{resplat} demonstrates that learned feed-forward recurrent updates provide an efficient alternative to costly per-scene iterative optimization. It initializes Gaussians from subsampled image grids, propagates rendering errors to Gaussians. For our voxel-aligned representation, an error attribution module aggregates image-space rendering residuals into the corresponding voxel features using Gaussian compositing weights. The structured and compact representation enables a lightweight sparse 3D U-Net to learn spatial corrections from high-resolution image residuals, without attention modules or $k$-nearest-neighbor searches in the refiner. Fig.~\ref{fig:iterative_refinement} shows rendering results at different refinement iterations.

\begin{figure*}[!t]
  \centering
  \begin{minipage}[c][0.1984\textwidth][s]{0.065\textwidth}
    \centering\scriptsize
    \vfill Original\\frustum\par\vfill\vfill
    Expanded\\frustum\par\vfill
  \end{minipage}\hfill
  \begin{minipage}[c]{0.93\textwidth}
    \includegraphics[width=\linewidth]{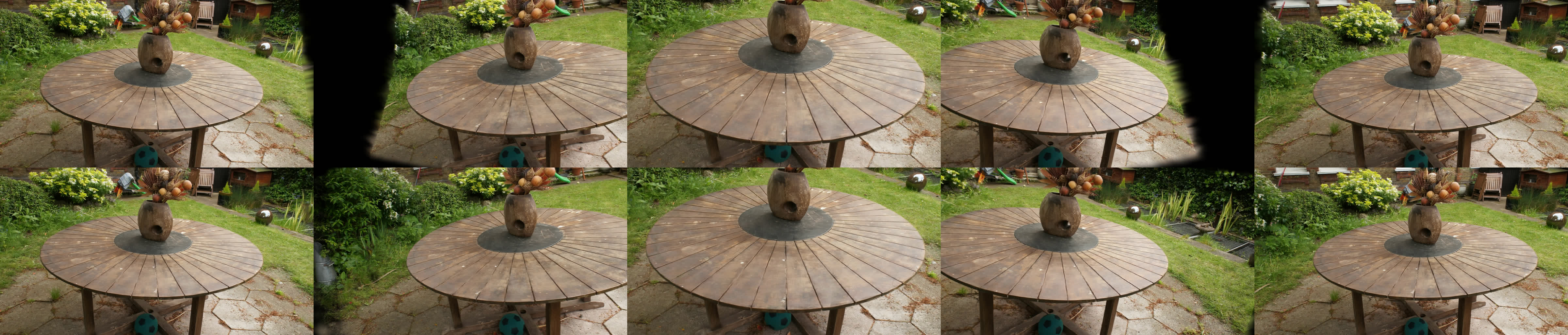}
  \end{minipage}
  \par\smallskip
  {\small (a) Spiral trajectory 1\par}
  \medskip
  \begin{minipage}[c][0.1984\textwidth][s]{0.065\textwidth}
    \centering\scriptsize
    \vfill Original\\frustum\par\vfill\vfill
    Expanded\\frustum\par\vfill
  \end{minipage}\hfill
  \begin{minipage}[c]{0.93\textwidth}
    \includegraphics[width=\linewidth]{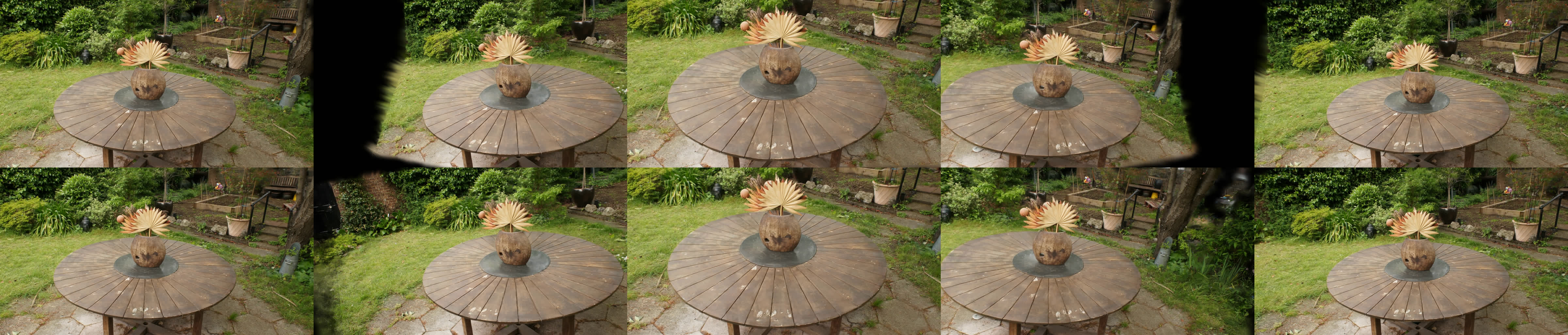}
  \end{minipage}
  \par\smallskip
  {\small (b) Spiral trajectory 2\par}
  \caption{Comparison along two spiral camera trajectories. For each trajectory, the top and bottom rows show renderings with the original and expanded ($\lambda=2$) reconstruction frusta, respectively. Corresponding columns use identical rendering poses and the original image intrinsics. Expanding the reconstruction frustum reduces missing regions near image boundaries.}
  \label{fig:frustum_expansion_spiral}
\end{figure*}
\subsection{Discussion}
Our ablation studies demonstrate the roles and benefits of the individual modules. Together, they support three key contributions of our framework.

\noindent\textit{\textbf{Frustum Voxel Representation (FVR).}}
FVR offers three key advantages. First, it allocates spatial resolution across near and distant regions according to perspective sampling, preserving fine-grained detail in image space. Second, it combines pixel-aligned sampling in the image plane with a structured 3D representation, aggregating multiple point observations within each voxel to reduce redundancy and mitigate cross-view inconsistencies. Partitioning the frustum along camera rays also avoids the need to select a scene-dependent, uniform world-space voxel size.
Third, its regular grid structure supports efficient spatial interactions through sparse 3D convolutions, providing the foundation for our network architecture.

\noindent\textit{\textbf{Hierarchical High-Resolution Lifting (HHRL).}}
Recovering 4K detail in a single stage is challenging and computationally demanding. HHRL provides a simple and effective approach to improving reconstruction fidelity by progressively enriching voxel features with higher-resolution image information. Given sufficient representational capacity, this coarse-to-fine strategy recovers fine details while easing training and reducing memory requirements compared with training all stages jointly.

\noindent\textit{\textbf{Error-Guided Sparse Refinement (ESR).}}
With ESR, our FVR-based framework forms a complete, closed-loop feed-forward reconstruction pipeline.
ESR extends feed-forward iterative refinement to voxel-aligned representations by attributing image-space rendering errors to voxel features. Benefiting from efficient sparse 3D convolutions, a refiner with 33M parameters supports error-guided refinement at 4K resolution without costly attention operations or nearest-neighbor searches. The compact representation also enables memory-efficient training.

\section{Reconstruct the Scene Outside the Base View Frustum}
\label{sec:expanded-base-frustum}
Our standard representation constructs a sparse frustum lattice in the coordinate system of a selected base camera. While directly applicable to downstream tasks such as 3D photography, it can be further extended to cover larger spatial extents.

\noindent\textbf{Expanded frustum lattice.}
We symmetrically expand the lateral dimensions of the frustum lattice
while keeping the depth planes unchanged. In our experiments, doubling
both lateral dimensions expands the lattice from
$402\times512\times960$ to $402\times1024\times1920$. To preserve the original sampling density, we keep the focal lengths
unchanged in frustum-pixel units and shift the principal point by half
the added width and height. This enlarges the field of view by adding
voxels around the original lattice, rather than increasing individual
voxel sizes. Only voxels supported by observed context points are
activated, and the expanded representation is processed by the same
network without any retraining.

\noindent\textbf{Preserving voxel resolution.} Because $f_x$ and $f_y$ remain unchanged in frustum-pixel units, the
expanded lattice does not enlarge individual voxels. It adds more
voxels around the original lattice and extends the representable
spatial region while retaining the original lateral sampling density.

\noindent\textbf{Rendering Results with the Expanded Frustum Voxel Grid.}
For rendering, we use
the original image intrinsic, geometry that was outside the original base frustum can now enter the rendered image. Figure~\ref{fig:frustum_expansion_spiral} compares renderings along two spiral camera trajectories using the original and expanded reconstruction frusta, with the rendering intrinsics unchanged.

\section{Evaluation Protocol.}\label{app:evaluation_protocol}
\textbf{DL3DV Benchmark.} DL3DV~\cite{dl3dv} camera trajectories generally approximate spherical or
ellipsoidal paths around a common scene region, with the cameras
oriented toward that region. This makes the dataset well suited for
constructing forward-facing novel-view synthesis protocols. 
We construct fixed-view evaluation protocols from held-out DL3DV
scenes that do not overlap with the training split. Camera angles are
defined using the camera optical axis relative to the base-camera
coordinate system, rather than the orbit angle of the camera center.
For the main five-view protocol, we select context frames whose
relative optical-axis yaw angles are closest to
$\{-35^\circ,-18^\circ,0^\circ,18^\circ,35^\circ\}$.
Four target frames are then selected near the interleaved yaw
positions
$\{-27^\circ,-9^\circ,9^\circ,27^\circ\}$.
The base frame occupies the central context slot. For benchmark scenes that do not cover the required viewing range, we fall back to ±20° or ±15°. 
We assign distinct frames to the desired angular slots using bipartite matching. The matching cost is dominated by the optical-axis yaw error, with small penalties for pitch variation and camera-radius variation. Target views are required to lie within the actual yaw range covered by the selected context cameras. 

For the 3-view and 9-view settings, we maintain the same angular range requirement while varying the number of context views. Different view-count settings may select different clips, even though the angular range requirement remains the same. On average, the 3-view, 5-view, and 9-view settings span 89, 107, and 140 frames in DL3DV, respectively (referring to sampled frames rather than original video frames), ensuring sparse-view reconstruction conditions.
Multiple clips can be selected from the same scene. We require the viewing directions of their base frames to differ by more than 45° to minimize angular overlap between clips. We select one to three clips per scene. For fair evaluation of 3D photos, we mask out regions outside the base-view frustum. Specifically, posed-Pi3X~\cite{pi3} and MultiviewUnimatch from DepthSplat~\cite{depthsplat} independently estimate target-view depth. Target points are transformed into the base-camera coordinate system and retained only if they lie within the finite base-view frustum lattice. We then intersect the valid masks produced by both depth estimators. All reported target-view metrics are computed exclusively within this fixed mask.

\noindent\textbf{Synthetic Dataset.}
We render 4K synthetic data using THuman~\cite{yu2021function4d} in Unreal Engine 5. Although DL3DV provides 4K images, most scenes show limited improvements over 2K resolution. This may be attributed to motion blur and other artifacts introduced by video-based frame extraction. Our synthetic dataset primarily focuses on human subjects. Following the DL3DV protocol, we uniformly sample context and target views along a spherical camera trajectory. 

\noindent\textbf{Other datasets.}
Existing NVS benchmarks, such as Tanks and Temples~\cite{knapitsch2017tanks}, Mip-NeRF 360~\cite{barron2022mipnerf360}, and LLFF~\cite{mildenhall2019llff}, satisfy our requirements for constructing forward-facing views. Therefore, we follow the same construction protocol described above. The evaluation protocol and benchmark will be publicly released alongside our code.
\begin{algorithm}[b]
\caption{Test Dataset Construction}
\label{alg:test-view-selection}
\begin{algorithmic}[1]
\Require Calibrated frames $\mathcal{F}$ and a base frame $b$
\Ensure Context views $\mathcal{C}$ and target views $\mathcal{T}$

\State Set the optical-axis yaw of the base frame to $0^\circ$
\State Compute the relative optical-axis yaw $\theta_i$ of every frame
\State $\mathcal{S}_c \gets
\{-35^\circ,-18^\circ,0^\circ,18^\circ,35^\circ\}$
\State $\mathcal{S}_t \gets
\{-27^\circ,-9^\circ,9^\circ,27^\circ\}$

\State Select distinct context frames closest to $\mathcal{S}_c$
\State Remove the selected context frames from $\mathcal{F}$

\State $\theta_{\min}\gets\min_{i\in\mathcal{C}}\theta_i$
\State $\theta_{\max}\gets\max_{i\in\mathcal{C}}\theta_i$

\State Keep target candidates satisfying
$\theta_{\min}\leq\theta_i\leq\theta_{\max}$
\State Select distinct target frames closest to $\mathcal{S}_t$

\State \Return $\mathcal{C},\mathcal{T}$
\end{algorithmic}
\end{algorithm}

\noindent\textbf{Evaluation.}
PSNR is computed from masked RGB MSE, aggregated within each miniscene by valid pixel count, and averaged equally across miniscenes. SSIM~\cite{ssim} and VGG-LPIPS~\cite{lpips} are evaluated after zeroing both images outside the mask. 

\section{Baseline Implementation Details.}\label{app:baseline_details}
We evaluate the pretrained LGTM~\cite{lgtm} configurations based on NoPoSplat~\cite{noposplat} and
DepthSplat~\cite{depthsplat}, denoted LGTM--NoPoSplat and LGTM--DepthSplat. The LGTM variants use textured Gaussian
representations and are distinguished from the original unmodified
backbones. All models are evaluated without per-scene training. Target
renders have resolution $1920\times1024$ or $3840\times2048$ where
available.

\subsection{LGTM--NoPoSplat}
Since NoPoSplat accepts only two input images per forward pass, a straightforward approach is to process the context views in pairs and aggregate the resulting pixel-aligned Gaussians from all context views. However, we empirically find that this strategy leads to severe performance degradation. Therefore, for LGTM with NoPoSplat, we adopt a more favorable evaluation setting: for each target view, we select the two nearest context cameras from the five available inputs. Although this introduces an unfair advantage for NoPoSplat, its performance remains slightly inferior to LGTM with DepthSplat even under this favorable setting, leaving our conclusions unchanged. Table~\ref{tab:noposplat_view_strategies} compares these strategies: selecting the two nearest context views yields higher PSNR and SSIM and lower LPIPS than fusing Gaussians from all five views at both 2K and 4K.
\begin{table}[t]
    \centering
    \caption{Comparison of two NoPoSplat input-view strategies at 2K and 4K. Best results within each resolution are shown in bold.}
    \label{tab:noposplat_view_strategies}
    \small
    \setlength{\tabcolsep}{3pt}
    \resizebox{\columnwidth}{!}{%
    \begin{tabular}{llccc}
        \toprule
        Resolution & Strategy & PSNR $\uparrow$ & SSIM $\uparrow$ & LPIPS $\downarrow$ \\
        \midrule
        2K & nearest2 & \textbf{21.9107} & \textbf{0.7938} & \textbf{0.2269} \\
           & stack5 / worldscale fusion & 17.9568 & 0.7173 & 0.3253 \\
        \midrule
        4K & nearest2 & \textbf{21.3536} & \textbf{0.7983} & \textbf{0.3013} \\
           & stack5 / worldscale fusion & 17.7172 & 0.7487 & 0.3684 \\
        \bottomrule
    \end{tabular}%
    }
\end{table}

The selected pair is processed at $4096\times2304$, with an internal geometry resolution of $512\times288$ and $8\times8$ Gaussian textures.
For cross-dataset evaluation, the $16{:}9$ input canvas preserves the
entire centered $15{:}8$ evaluation field of view. Missing vertical
content is replicate-padded, and Gaussians originating in padding are
removed. The representation is rasterized directly at the evaluation
resolution using the target intrinsics.

\subsection{LGTM--DepthSplat}
DepthSplat and ReSplat naturally satisfy our input resolution and view-count requirements, requiring no additional modifications. LGTM-DepthSplat jointly processes all five context views at $3840 \times 2048$, uses $960 \times 512$ geometry features and $4 \times 4$ textures, and predicts a single representation per miniscene.

\subsection{Mipsplatting and BoundedGS}
To ensure a well-tuned comparison with optimization-based baselines, we conduct extensive experiments across five scenes to investigate the effects of different optimization settings. To investigate the impact of COLMAP~\cite{colmap} initialization point counts, we first construct a large candidate point cloud by increasing SIFT~\cite{sift} feature budgets, lowering contrast thresholds, using denser scale-space sampling, and enabling pose-guided matching. Camera intrinsics and extrinsics are fixed to the benchmark calibration. We allow two-view tracks, with a minimum triangulation angle of $0.5^\circ$ and a maximum reprojection error of 2 pixels. From this shared candidate pool, we construct nested subsets containing 30K, 50K, and 80K points through deterministic spatially stratified sampling over $32 \times 32$-pixel observation cells. Additionally, we include 5K and 15K initialization points obtained using the more stringent criteria of the default COLMAP configuration.

Beyond COLMAP initialization, we also initialize point clouds using depths predicted by MultiviewUnimatch, the multi-view depth estimator from DepthSplat~\cite{depthsplat}. We rank candidate points by their depth confidence scores and select different numbers of initialization points accordingly. Table~\ref{tab:initialization_ablation} compares COLMAP and MultiviewUnimatch initialization for Mip-Splatting using five input views at 2K resolution. MultiviewUnimatch yields substantially better results. Increasing the number of initialization points from 300K to 1M improves PSNR by only 0.03\,dB and reduces LPIPS by 0.0014, while requiring approximately $1.5\times$ the optimization time.

Table~\ref{tab:splitting_threshold_ablation} examines splitting under the same five-view protocol. At 300K points, enabling splitting with a threshold of 0.0004 improves the result. We adopt this threshold with 300K MultiviewUnimatch points. Overall, under sparse-view settings, more Gaussians do not necessarily lead to better reconstruction quality due to insufficient geometric constraints. While excessive Gaussians can achieve an input-view PSNR of up to 40 dB, they often generalize poorly to novel views. Therefore, we adopt an initialization strategy with 300K points and enable densification.

To determine the appropriate number of optimization iterations, we further compare 5,000 and 15,000 iterations, with densification ending at iterations 2,500 and 7,500, respectively. The results show that 15,000 iterations yield slightly worse reconstruction quality than 5,000 iterations, indicating that 5,000 iterations are sufficient. Ultimately, we adopt a densification threshold twice that used in dense-view reconstruction, initialize with 300K points from MultiviewUnimatch, and optimize for 5,000, 3,000, and 9,000 iterations for the 5-view, 3-view, and 9-view settings, respectively.
\begin{table}[t]
\centering
\small
\setlength{\tabcolsep}{4pt}
\caption{Initialization ablation for Mip-Splatting from five DL3DV scenes. All runs use 15,000 iterations with default densification through iteration 7,500. Best results are shown in bold.}
\label{tab:initialization_ablation}
\resizebox{\columnwidth}{!}{%
\begin{tabular}{lrc rrr}
\toprule
Initialization & Points & Threshold &
PSNR $\uparrow$ & SSIM $\uparrow$ & LPIPS $\downarrow$ \\
\midrule
COLMAP   & 5K    & 0.0002  & 15.43 & 0.6708 & 0.3844 \\
COLMAP   & 15K   & 0.0002  & 15.74 & 0.6997 & 0.3664 \\
COLMAP   & 30K   & 0.0002  & 15.79 & 0.7126 & 0.3572 \\
COLMAP   & 50K   & 0.0002  & 15.79 & 0.7227 & 0.3487 \\
COLMAP   & 80K   & 0.0002  & 15.78 & 0.7231 & 0.3453 \\
\midrule
MultiviewUnimatch & 80K   & 0.0002  & 21.11 & 0.7929 & 0.2561 \\
MultiviewUnimatch & 300K  & 0.0002  & 21.68 & 0.7976 & 0.2336 \\
MultiviewUnimatch & 1000K & 0.0002  & \textbf{21.71} & \textbf{0.7981} & \textbf{0.2322} \\

\bottomrule
\end{tabular}%
}
\end{table}

\begin{table}[t]
\centering
\small
\setlength{\tabcolsep}{4pt}
\caption{Effect of the splitting threshold on five-view 2K Mip-Splatting reconstruction. Best results are shown in bold.}
\label{tab:splitting_threshold_ablation}
\resizebox{\columnwidth}{!}{%
\begin{tabular}{lrc rrr}
\toprule
Initialization & Points & Threshold & PSNR $\uparrow$ & SSIM $\uparrow$ & LPIPS $\downarrow$ \\
\midrule
MultiviewUnimatch & 80K   & Off    & 22.41 & 0.8093 & 0.2181 \\
MultiviewUnimatch & 300K  & Off    & 22.93 & 0.8245 & 0.2345 \\
MultiviewUnimatch & 300K  & 0.0004 & \textbf{22.99} & \textbf{0.8302} & 0.2347 \\
MultiviewUnimatch & 1000K & 0.0004    & 22.38 & 0.8088 & \textbf{0.2143} \\
\bottomrule
\end{tabular}%
}
\end{table}


\section{Details of 4K4World.}\label{app:4k4world_details}
\subsection{Network Details and Voxel Parameters}\label{app:network_voxel_parameters}
The base network learns coarse geometry and appearance using a sparse 3D U-Net with 192 input channels, employing two downsampling stages. The subsequent high-resolution lifting networks adopt lightweight architectures with only one downsampling stage. We use features from layers 1, 3, 6, and 12 of MobileNetV3~\cite{mobilenetv3}, and layers 2, 5, 8, and 11 of DINOv2~\cite{dinov2}. Unlike conventional voxel-aligned methods, which often struggle to balance scene scale and voxel size across diverse scenarios, such as indoor, outdoor, and object-centric scenes, our voxels are pixel-aligned along camera rays. For an input image of resolution $3840 \times 2048$, our voxel grid has a spatial resolution of $960 \times 512$ and 402 depth planes, consisting of 384 uniformly spaced planes and 18 disparity-spaced planes that together cover the full depth range. This eliminates the need to explicitly specify the voxel size.

\subsection{Voxelization}\label{app:voxelization}
Given $V$ calibrated context views, we first predict depth
maps $\{D_j\}_{j=1}^{V}$ using MultiviewUnimatch, the multi-view depth estimator
from DepthSplat~\cite{depthsplat}. Each valid depth pixel
$\bm{p}=(p_x,p_y)$ in view $j$ is back-projected into 3D
and transformed into the base camera coordinate system:
\begin{equation}
\bm{x}_p =
T_{0 \leftarrow j}
\left(
D_j(\bm{p})K_j^{-1}\tilde{\bm{p}}
\right),
\label{eq:app_point_unprojection}
\end{equation}
where $\tilde{\bm{p}}=(p_x,p_y,1)^\top$ and
$T_{0 \leftarrow j}$ denotes the rigid transformation
from camera $j$ to the base camera. Each 3D point is then assigned to a discrete frustum voxel
according to its projection in the base camera and its
nearest depth plane:
\begin{equation}
\begin{aligned}
(u_p,v_p) &=
\operatorname{Quantize}
\left(\pi(K_0\bm{x}_p)\right),\\
s_p &= \arg\min_s |z_p-z_s|,\\
\bm{q}_p &= (u_p,v_p,s_p),
\end{aligned}
\label{eq:app_point_voxel_mapping}
\end{equation}
where $\pi(\cdot)$ denotes perspective division and
$z_p$ is the depth of $\bm{x}_p$ in the base camera frame.

\subsection{Perspective-aware Gaussian Decoding}\label{app:gaussian_decoding} Notably, instead of directly predicting Gaussian scales in world coordinates, we predict Gaussian scales in normalized space, inspired by SHARP~\cite{sharp}. The final scale is factorized into a geometry-derived base scale and a learned multiplicative adjustment:
\begin{equation}
\bm{s}^{\mathrm{final}}=\bm{s}^{\mathrm{base}}\odot\bm{m}(\Delta\bm{s}),
\end{equation}
where $\bm{s}^{\mathrm{base}}$ is initialized from the frustum voxel geometry, $\Delta\bm{s}\in\mathbb{R}^{3}$ is predicted by the Gaussian head, and $\bm{m}(\cdot)$ converts the unconstrained network output into a bounded positive multiplier. Each active frustum voxel produces one Gaussian. Let a voxel be located at depth $z$, and let the lateral resolution of the frustum lattice be $H\times W$. We initialize the lateral Gaussian scales according to the projected footprint of one frustum voxel:
\begin{equation}
s_x^{\mathrm{base}}=z\frac{2p}{W},\qquad
s_y^{\mathrm{base}}=z\frac{2p}{H},
\end{equation}
where $p$ denotes the pixel-coverage parameter. We use $p=1$, such that the initial Gaussian footprint approximately corresponds to one lateral frustum cell. The axial scale is initialized from the geometric mean of the two lateral scales:
\begin{equation}
s_z^{\mathrm{base}}=\gamma\sqrt{s_x^{\mathrm{base}}s_y^{\mathrm{base}}},
\end{equation}
where $\gamma$ is the axial-scale ratio. We set $\gamma=1$ in all experiments. The complete base scale is therefore
\begin{equation}
\bm{s}^{\mathrm{base}}=
\begin{bmatrix}
s_x^{\mathrm{base}},&
s_y^{\mathrm{base}},&
s_z^{\mathrm{base}}
\end{bmatrix}.
\end{equation}

The resulting scale $\bm{s}^{\mathrm{final}}$ is defined in a depth-weighted projective frustum coordinate system rather than in the Euclidean scene space. We denote this coordinate system as
\begin{equation}
\bm{q}=
\begin{bmatrix}
Zx_{\mathrm{ndc}},&
Zy_{\mathrm{ndc}},&
Z
\end{bmatrix}^{\mathsf T}.
\end{equation}

Let $\bm{r}\in\mathbb{R}^{4}$ be the predicted quaternion and $\bm{R}(\bm{r})\in SO(3)$ its normalized rotation matrix. The covariance in the projective frustum coordinate system is constructed as
\begin{equation}
\bm{\Sigma}_{\mathrm{frustum}}
=\bm{R}(\bm{r})
\operatorname{diag}\left((\bm{s}^{\mathrm{final}})^2\right)
\bm{R}(\bm{r})^{\mathsf T}.
\end{equation}

Given a frustum-plane intrinsic $(f_x,f_y,c_x,c_y)$ and a plane resolution $H\times W$, the linear mapping from the projective frustum coordinates to the base-camera coordinate system is
\begin{equation}
\bm{A}=
\begin{bmatrix}
\dfrac{W}{2f_x}&0&\dfrac{W/2-c_x}{f_x}\\[6pt]
0&\dfrac{H}{2f_y}&\dfrac{H/2-c_y}{f_y}\\[6pt]
0&0&1
\end{bmatrix}.
\end{equation}
The final three-dimensional covariance is then
\begin{equation}
\bm{\Sigma}_{\mathrm{3D}}
=\bm{A}\bm{\Sigma}_{\mathrm{frustum}}\bm{A}^{\mathsf T}.
\end{equation}

We pack the symmetric covariance matrix into six values:
\begin{equation}
\operatorname{pack}(\bm{\Sigma}_{\mathrm{3D}})
=
\begin{bmatrix}
\Sigma_{00},&
\Sigma_{01},&
\Sigma_{02},&
\Sigma_{11},&
\Sigma_{12},&
\Sigma_{22}
\end{bmatrix}.
\end{equation}
The Gaussian rasterizer directly consumes this precomputed covariance. When NDC-scale rendering is enabled, the predicted projective scales and quaternion are not independently passed to the rasterizer as standard Euclidean 3DGS parameters. Instead, they are jointly converted into a camera-aware three-dimensional covariance before rasterization.
\subsection{Error Attribution.}\label{app:error_attribution}
Error attribution converts image-space residuals into per-Gaussian feedback for the recurrent refiner. At refinement iteration $k$, we render the current Gaussian representation from the context cameras and compare the rendered images with the corresponding input images. The same attribution operation is applied to RGB residuals and CNN feature residuals on their respective pixel grids. It uses context views only; target images are not required for refinement at inference.

\noindent\textbf{Contribution-weighted aggregation.}
Let $\bm{e}_j^k(p)$ denote a residual vector at pixel $p$ in context view $j$, and let $M_j(p)$ denote its validity mask. For the depth-sorted Gaussians contributing to this pixel, the alpha-compositing weight is
\begin{equation}
w_{jpi}^k=T_{jpi}^k\alpha_{jpi}^k,\qquad
T_{jpi}^k=\prod_{t\prec_{j,p} i}(1-\alpha_{jpt}^k),
\label{eq:attribution_compositing_weight}
\end{equation}
where $\alpha_{jpi}^k$ is the effective opacity of Gaussian $i$ at that pixel, including its projected Gaussian response, and $t\prec_{j,p}i$ denotes a Gaussian encountered before $i$ along the viewing ray. The transmittance $T_{jpi}^k$ accounts for occlusion by preceding Gaussians. We aggregate residuals across pixels and context views as
\begin{equation}
\bm{a}_i^k
=\sum_{j,p}M_j(p)\,w_{jpi}^k\,\bm{e}_j^k(p).
\label{eq:error_attribution}
\end{equation}
Thus, a Gaussian receives stronger feedback from pixels to which it contributes more, whereas occluded or noncontributing Gaussians receive little or no feedback from those pixels. These weights describe rendering contributions rather than geometric visibility alone. Since each occupied voxel produces one Gaussian, the aggregated RGB and feature residuals can be associated directly with that voxel to form the error descriptor $E_k(q)$ used in the main text. The descriptor is supplied to the sparse refiner together with the current voxel features; it is not itself a parameter update. During refiner training, the error descriptors are treated as stop-gradient inputs, as described in the main text.

\noindent\textbf{Equivalent auxiliary-attribute formulation.}
For fixed Gaussian geometry, opacities, and compositing weights, rendering is linear in auxiliary per-Gaussian attributes $\bm{v}_i$. Define the rendered attribute map as $\mathcal{R}_j(\bm{v})(p)=\sum_i w_{jpi}^k\bm{v}_i$. Equation~\eqref{eq:error_attribution} is the transpose of this linear aggregation applied to the masked residuals. It can therefore be expressed as
\begin{equation}
\bm{a}_i^k
=\left.
\frac{\partial}{\partial\bm{v}_i}
\sum_{j,p}\left\langle
M_j(p)\bm{e}_j^k(p),
\mathcal{R}_j(\bm{v})(p)
\right\rangle
\right|_{\bm{v}=\bm{0}}.
\label{eq:virtual_color_gradient}
\end{equation}
Here the residuals and compositing weights are held fixed, and differentiation is only with respect to the auxiliary attributes. Consequently, this expression recovers the weighted residual sum rather than a gradient with respect to Gaussian positions, scales, or opacities. The zero attributes are a convenient evaluation point; the derivative is independent of their values because the attribute rendering is linear. This formulation avoids storing an explicit Gaussian--pixel correspondence matrix, but requires auxiliary attribute rasterization and a rasterizer backward pass.

\noindent\textbf{Direct CUDA implementation.}
Our inference implementation evaluates Eq.~\eqref{eq:error_attribution} directly, without auxiliary attributes or a rasterizer backward pass. For each image tile, a dedicated CUDA kernel traverses depth-sorted Gaussians, computes their alpha-compositing weights on the fly, and accumulates the masked RGB and feature residuals into per-Gaussian buffers. Channel-wise partitioning and warp-level reductions reduce atomic updates. The implementation avoids materializing a tensor of weights for every pixel--Gaussian pair. It computes the same contribution-weighted sum as the auxiliary-attribute formulation, up to floating-point accumulation order.

The context-image feature maps are fixed and reused across refinement iterations. In contrast, rendered residuals and compositing weights are updated using the current Gaussians at each iteration, allowing feedback to reflect the latest reconstruction. The resulting descriptors drive feed-forward recurrent feature updates; no per-scene parameter optimization is required at inference.

We evaluate inference efficiency using two refinement iterations, with both error attribution and target rendering performed at 4K resolution. Across the two iterations, the optimized implementation reduces error attribution time from 2.572\,s to 0.695\,s, corresponding to an approximately $3.70\times$ speedup. This timing comparison concerns the attribution stage, rather than the complete reconstruction and rendering pipeline.
\makeatletter
\let\addcontentsline\supplement@addcontentsline
\makeatother

\end{document}